%% file: arxiv_paper.tex
\pdfoutput=1
\documentclass[10pt,a4paper,logo,copyright]{nvidiatechreport}

\input{math_commands.tex}   

\usepackage{natbib}         
\setcitestyle{authoryear,round,citesep={;},aysep={,},yysep={;}}  
\usepackage{subcaption}     
\usepackage{wrapfig}        
\usepackage{multirow}       
\graphicspath{{figures/}}

\renewcommand{\topfraction}{0.9}
\renewcommand{\textfraction}{0.07}
\renewcommand{\floatpagefraction}{0.75}
\makeatletter
\@ifundefined{AB@authnote}{}{\renewcommand\AB@authnote[1]{}}
\@ifundefined{AB@affilnote}{}{\renewcommand\AB@affilnote[1]{}}
\makeatother

\title{Beyond Fixed Budgets: Efficient KV Cache Eviction via Adaptive Top-$p$ (ATP)}

\author{Yael Baron\textsuperscript{*}}
\author{Eran Shachar}
\author{Shai Rozenberg}
\author{Ran Zilberstein}
\author{Yonatan Geifman}
\affil{NVIDIA}

\begin{document}

\begin{abstract}
Large language models accept contexts of hundreds of thousands of tokens, but serving them at that length remains costly: the key--value (KV) cache grows linearly with the input, so memory, not model quality, is often what bounds the context a deployment can afford. KV cache eviction reduces that cost by retaining only part of the cache, but most methods fix the retained budget, or a cumulative-attention target, before the prompt is seen. We propose using attention statistics produced during prefill as runtime signals for deciding how much each layer should retain. We introduce Adaptive Top-$p$ (ATP), a training-free method that sets a cumulative-mass target for each layer and prompt from two prefill statistics, attention concentration and adjacent-layer stability, and retains tokens up to that target under a hard per-layer capacity cap. Retained cache size thus becomes an output of the prompt. Under a $50\%$ KV cache budget cap, ATP keeps only about $25\%$ of the full KV cache, at an accuracy cost of $0.25$ points on RULER at 128K context length on Qwen3-30B-A3B, and on LongBench it stays within one point of full-cache accuracy on all four models evaluated. Its benefit is input-adaptive sizing under a fixed provisioning ceiling: memory a fixed budget would reserve is left unallocated.
\end{abstract}

\maketitle

\begingroup
\renewcommand{\thefootnote}{\fnsymbol{footnote}}
\footnotetext[1]{Main contributor. Contact: \texttt{ybaron@nvidia.com}}
\endgroup

\section{Introduction}
\label{introduction}

Long-context language models support applications such as document question answering, reasoning across multiple sources, and code completion~\citep{longbench}. Autoregressive transformers cache past key and value representations to avoid recomputation, but the uncompressed KV cache grows linearly with sequence length. Full attention repeatedly accesses these entries during decoding, making long contexts costly in both memory capacity and data movement. KV cache eviction reduces this footprint by retaining only selected entries~\citep{h2o}. The challenge is deciding which entries to retain and how much cache a particular prompt requires.

Many eviction methods adapt token selection or budget allocation while keeping total retention prescribed in advance. SnapKV~\citep{snapkv} selects important positions per head using attention from a prompt-end observation window. PyramidKV~\citep{pyramidkv} distributes a total budget across layers according to a depth-dependent schedule, while Ada-KV~\citep{adakv} reallocates a layer's budget across heads. Top-$p$ sparse attention instead adapts the number of tokens used during decoding to a prescribed cumulative-attention target~\citep{twilight,tactic}. Our focus is adapting the target itself from the current prompt's prefill attention statistics to determine which prompt KV entries are physically retained, within an explicit capacity ceiling.

Our motivation is that concentration and inter-layer agreement are distinct properties of
prefill attention: adjacent layers can attend sharply to different token sets, and this behavior
varies across models and tasks. This suggests deriving each layer's retention from the current prompt's attention
dynamics, rather than from entropy alone or a fixed depth schedule.

We introduce \emph{Adaptive Top-$p$ (ATP)}, a training-free method that makes realized KV cache size depend on each prompt's prefill attention dynamics while enforcing a hard capacity ceiling. Rather than prescribing how many entries each layer retains, ATP combines attention concentration with adjacent-layer stability to set a cumulative-mass target for each layer. It then retains tokens in descending order of salience until their cumulative score reaches the target or the capacity ceiling is met, whichever comes first. Each layer's cache is compressed once during prefill, with no further selection during decoding, while preserving a rectangular cache layout. We use one configuration per capacity setting across all evaluated models and tasks, without per-model or per-task calibration.

We evaluate ATP against six KV cache eviction baselines on two comprehensive
long-context benchmarks, RULER~\citep{ruler} and LongBench~\citep{longbench}.
Under the same provisioning ceiling, ATP reclaims more KV cache memory than
fixed-budget methods, retaining less than the cap when a prompt's attention
dynamics support stronger compression.

Our contributions are:
\begin{itemize}
    \item \textbf{Inter-layer stability as a runtime signal:} an empirical characterization of concentration and adjacent-layer stability as distinct prefill signals.
    \item \textbf{Adaptive Top-$p$ (ATP):} a training-free method that converts these signals into cumulative-mass targets for each prompt and layer, making the retained cache size an output of the prompt's prefill dynamics while respecting a configured capacity ceiling at every layer.
    \item \textbf{Automatic budget selection under fixed provisioning:} ATP sets each prompt's retention from prefill statistics without per-model or per-task calibration. Input-adaptive sizing is the mechanism; the value is the memory it frees, since ATP uses only part of the cap that a fixed-budget method spends in its entirety.
\end{itemize}

\section{Related Work}
\label{related_work}

\subsection{Fixed and Structured KV Cache Eviction}
 
KV caches exhibit substantial redundancy \citep{h2o,snapkv}; whether the safely removable fraction varies across prompts, tasks, layers, and models is the hypothesis this paper tests.

Existing methods estimate token importance from several signal groups. Historical attention statistics capture accumulated importance or its persistence: H2O \citep{h2o} and KeyFormer \citep{adnan2024keyformer} retain attention-dominant tokens, and Scissorhands \citep{liu2023scissorhands} exploits the tendency of importance to persist across decoding steps. Query-conditioned signals infer future relevance from the current query, as in TOVA \citep{oren2024tova}, or from a prompt-end observation window, as in SnapKV \citep{snapkv}. Attention-free signals use key-vector distinctiveness in KeyDiff \citep{keydiff} or positional structure in StreamingLLM \citep{streamingllm}. Whichever signal selects the tokens, the selection remains constrained by a prescribed capacity, window, or compression ratio.

Alternatively, PyramidKV \citep{pyramidkv} observes that different layers often require different retention rates and introduces a predetermined depth-dependent budget schedule. FastKV \citep{fastkv} separately controls token propagation during prefill and KV retention.
PoD \citep{pod} groups layers offline according to distant-attention similarity and shares distant-token representations. 
Despite these different selection rules, 
all these methods use the entire allocated KV cache budget, unlike ATP, which treats the budget as an upper bound with the compression computed per prompt and layer.

\subsection{Adaptive KV Budget Allocation}
A different approach adapts how a prescribed total budget is distributed across model
components. Ada-KV \citep{adakv} reallocates a fixed layer budget across attention heads; CAKE
\citep{cake} divides a model-wide budget among layers using attention dispersion and shift;
DynamicKV \citep{dynamickv} and LAVA \citep{lava} derive allocations from task-dependent
activation patterns and attention-output loss. Entropy-guided KV caching
\citep{entropy-guided-kv} maps layer entropy to budgets within predefined bounds. Though
adaptive, all operate under a fixed total memory allocation.

More recent methods determine the cache size through auxiliary control signals: ReFreeKV
\citep{ni2026refreekv} applies a universal fixed \(1\%\) attention-norm threshold, GVote
\citep{tang2025gvote} samples possible future query states and retains the union of the keys they
select, and AdaK \citep{shao2026adak} estimates decoding-time ceilings from query entropy or
offline task profiles, recording budgets without physically evicting entries. They relax fixed
token budgets but remain governed by a fixed criterion, synthetic future queries, or offline task
information.

A related line adapts sparse decode computation by cumulative-attention mass. Borrowing from
nucleus sampling~\citep{topp}, Twilight~\citep{twilight} and Tactic~\citep{tactic} use a fixed
top-$p$ threshold to select the smallest set of keys reaching a prescribed attention mass, and use
the resulting selection for sparse attention during decode. Twilight applies this rule after an
initial sparse-selection stage, whereas Tactic estimates the key count through clustering and
distribution fitting. Their retained counts vary with the input, but the threshold
itself does not. EntropyInfer \citep{entropyinfer} adapts prefill computation using segment-level
entropy but delays cache compression until output tokens are observed.

ATP instead treats its maximum budget as an upper bound. During a single prefill sweep, it physically evicts entries and adapts the cumulative-attention threshold for each prompt and layer using attention concentration and adjacent-layer stability. It requires no offline task or model profiling, decoding-time observations, learned policy, or synthetic future queries.

\section{Method}
\label{method}
\subsection{Attention Dynamics in Dense Transformers}
\label{sec:attn_dynamics}
The eviction methods we compare against are configured with the retained budget itself, a
capacity or a compression ratio; whether that budget is then applied uniformly or redistributed
across layers and heads (Section~\ref{related_work}), its total is fixed before the prompt is
seen. Methods that select by cumulative attention mass instead prescribe one global mass target:
the token count varies with the input, but the target does not. Either way something is settled
before the prompt is seen --- a budget in the first case, a mass target in the second. The
profile may still vary by layer or by head, as in PyramidKV, DynamicKV and Ada-KV, but the rule
that produces it is fixed independently of the prompt. This paper tests whether
prompt-dependent prefill signals can relax that assumption.

Deriving retention from the prompt itself efficiently requires runtime signals that distinguish between
inputs and can be computed during the existing prefill pass, without offline profiling or an
additional forward pass. Since attention patterns depend on the current prompt and are available
throughout the layer stack, we examined whether their prefill attention dynamics could provide such signals.

\begin{figure}[tb]
\begin{center}
\includegraphics[width=\linewidth]{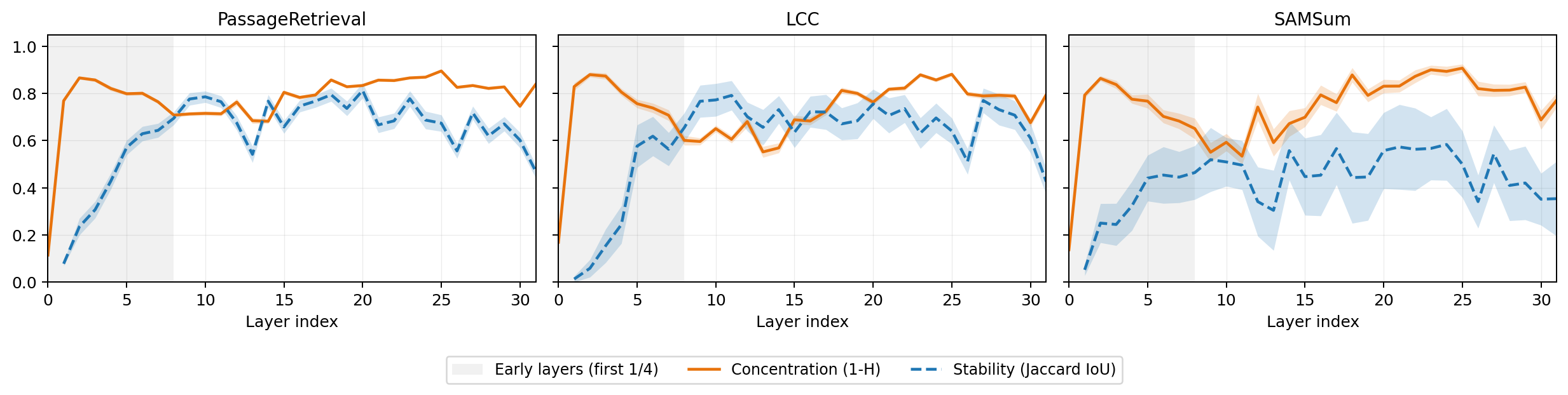}
\end{center}
\caption{Concentration $C^{(\ell)}$ and Stability $S^{(\ell)}$ per layer on Llama-3.1-8B, for
three LongBench tasks. The same measurements on all four models are in
Appendix~\ref{app:attn_dynamics}.}
\label{fig:attn_dynamics_main}
\end{figure}

We measure two quantities per layer. \emph{Concentration} $C^{(\ell)}$ is the complement of the
log-normalized attention entropy; it measures how peaked the layer's attention is and is already
used by entropy-based allocation methods \citep{meda,entropy-guided-kv,cake}. \emph{Stability}
$S^{(\ell)}$, which we introduce as a runtime retention signal, is the Jaccard overlap between the above-uniform attention sets
of layers $\ell$ and $\ell-1$: it compares which tokens the two layers attend to, not how much
attention they receive. Figure~\ref{fig:attn_dynamics_main} and its cross-model counterpart in
Appendix~\ref{app:attn_dynamics} show three things.

\textbf{Observation 1} \emph{The two signals do not move together. On Llama-3.1-8B concentration
enters a high-concentration regime within the first few layers, while stability starts low and
rises gradually later in the model: those early layers are already
peaked, but on a token set that is still turning over from one layer to the next.}

\noindent A layer can therefore be sharply peaked and unstable at once --- a regime concentration
cannot report on by itself.

\textbf{Observation 2} \emph{How high stability settles depends on the task. Over the layers
above the early region of the model it is markedly lower on dialogue summarization than on
passage retrieval or code completion.}

\textbf{Observation 3} \emph{The depth trend varies between models. Concentration does not
saturate early in every model.}

\noindent Appendix~\ref{app:attn_dynamics} gives the per-task levels and the per-model depth
shapes behind both observations.

\noindent The common pattern across models is that stability begins low and rises across the
early layers. The ordering of the two signals, however, is model-dependent;
Appendix~\ref{sec:a_signals} quantifies the disagreement as a correlation between per-model depth profiles.

This motivates the hypothesis underlying ATP: the number of tokens retained at a layer
should be decided from that layer's attention dynamics, taking both its entropy and its stability
with respect to the previous layer into account, so that eviction becomes more aggressive when
high concentration is corroborated by high stability. Since both signals vary with the input, so
does the resulting budget. We ablate stability from the rule in
Section~\ref{sec:a_ablations}.

\subsection{ATP: Adaptive Top-\texorpdfstring{$p$}{p} Module}
\label{sec:atp_module}

\paragraph{Setting and notation.}
For a prompt of $N$ tokens, two windows are used below and are distinct: the \emph{trailing
window} is the last $w_{\mathrm{tr}}$ tokens, which are never evicted, so the context immediately
preceding generation stays contiguous rather than gapped; the remainder is the prunable prefix
$\mathcal{P}$. The \emph{observation window} is the final $w$ query positions, used as probes to
score that prefix, as introduced by SnapKV~\citep{snapkv}. Following SnapKV, the layer is read from those probes
alone: $A^{(\ell)}_{h,i,j}$ is the post-softmax attention weight at layer $\ell$ and head $h$ from
a probe position $i$ to a key position $j$, under causal masking \citep{flashattention}. Only
those rows are ever formed, and the softmax normalizes over keys, so each is the row the full
attention would produce. Layer $\ell$ stores one key and one value entry per position,
$\mK^{(\ell)}$ and $\mV^{(\ell)}$.

\begin{figure}[t]
\begin{center}
\begin{subfigure}[b]{0.51\linewidth}
  \begin{center}
  \includegraphics[width=\linewidth]{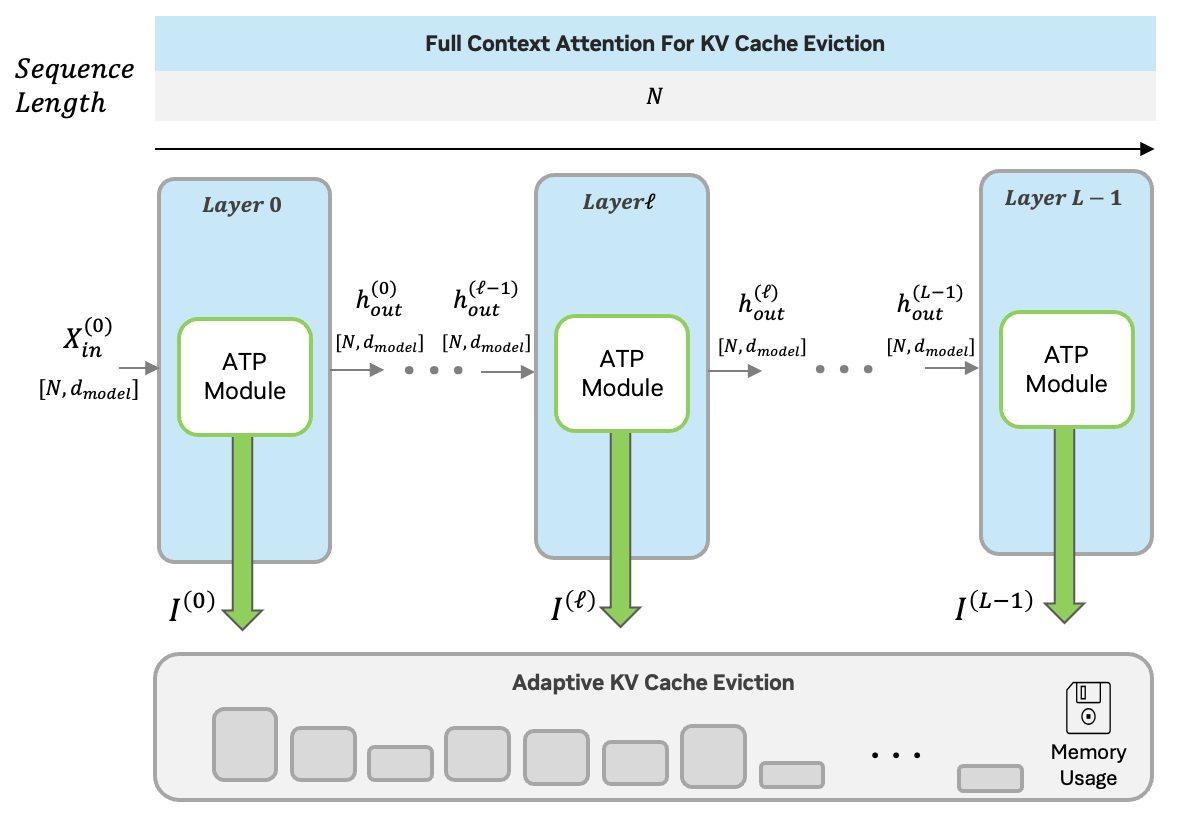}
  \end{center}
  \caption{}
  \label{fig:atp_module}
\end{subfigure}
\hfill
\begin{subfigure}[b]{0.44\linewidth}
  \begin{center}
  \includegraphics[width=\linewidth]{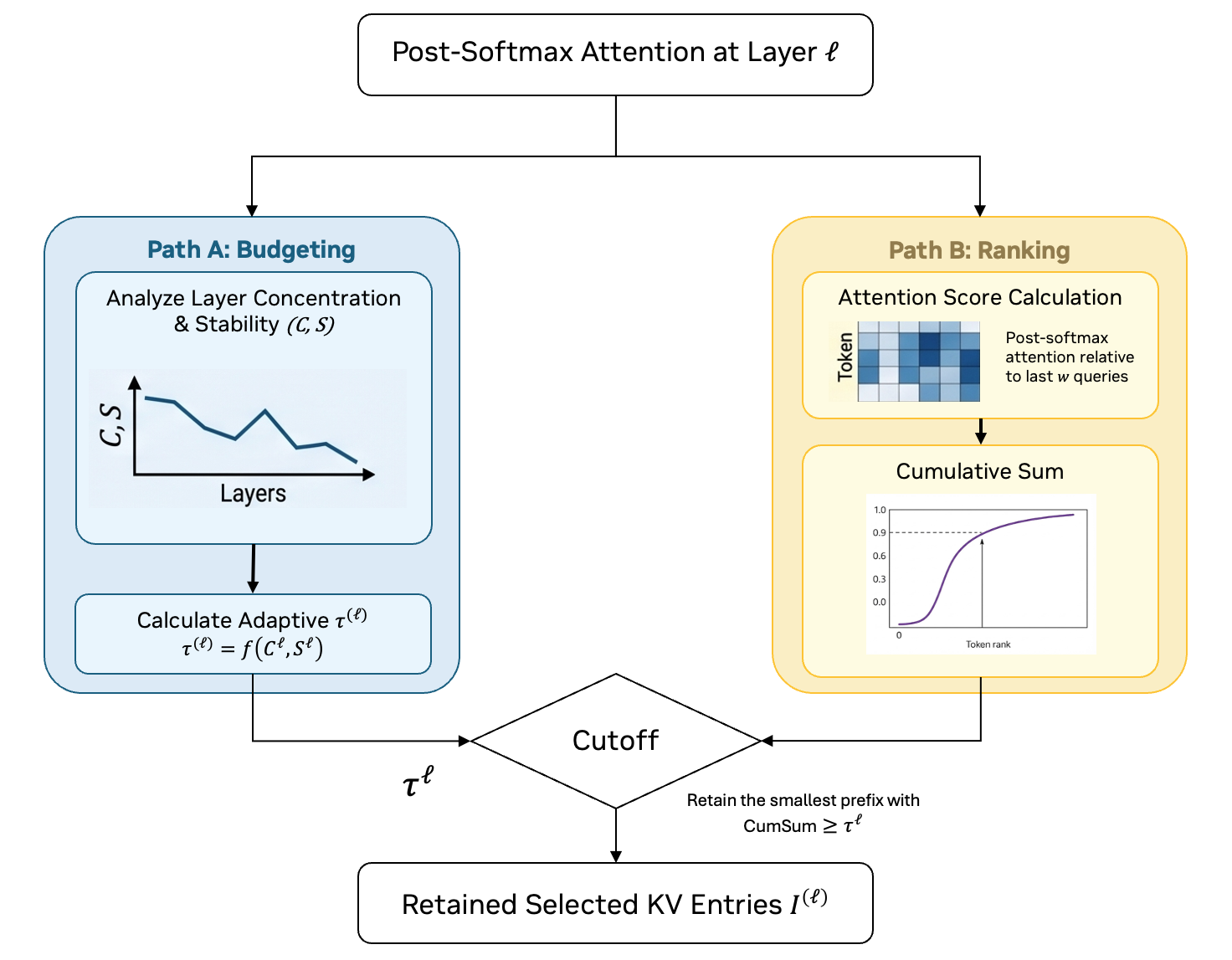}
  \end{center}
  \caption{}
  \label{fig:atp_algorithm}
\end{subfigure}
\end{center}
\caption{Overview of ATP. \textbf{(a)} At each layer, ATP selects which KV entries are written to
the persistent cache. \textbf{(b)} The ATP module at layer $\ell$ comprises two paths over the
same $w$ probe queries: Path A returns the threshold $\tau^{(\ell)}$, and Path B ranks the prefix
tokens and retains the shortest prefix whose cumulative salience score reaches $\tau^{(\ell)}$,
giving $\mathcal{I}^{(\ell)}$.}
\label{fig:atp_overview}
\end{figure}

Each layer executes two paths over those probe queries
(Figure~\ref{fig:atp_algorithm}): \textbf{Path A} (Section~\ref{sec:path_a}) sets the threshold
$\tau^{(\ell)}$ and \textbf{Path B} (Section~\ref{sec:path_b}) applies it as a cumulative cutoff
on a ranking of the prefix tokens. The two paths aggregate the probe queries differently: Path A
sums over them, since its entropy and its above-uniform mask are read off the magnitudes of one
distribution and so require a genuine mixture of the probe rows, whereas Path B takes a maximum,
since only the induced order matters and a maximum keeps a key that any single probe query finds
decisive. Appendix~\ref{app:ablations} develops the argument and measures the cost of exchanging
the two.
Eviction is applied once, when a layer finishes prefill, and the index set is
then fixed: finalized caches are never revisited and no further decisions are made during
generation, so each decode query attends over the retained entries alone and KV cache memory and
attention bandwidth scale with the retained count rather than with $N$.

\subsubsection{Path A: Budget Allocation via Adaptive Thresholding}
\label{sec:path_a}

Path A decides \emph{how much of its KV cache} the layer must keep. Its output is a single threshold $\tau^{(\ell)}$
per layer, which states the fraction of Path B's normalized
salience score the retained set must cover; Path B then turns that fraction into a token count.
Note that $\tau^{(\ell)}$ is not a fraction of raw attention probability: the vector it is applied
to has been value-scaled, aggregated over heads and pooled. Everything Path A needs is read off
one distribution, $\tilde{\va}^{(\ell)}$: the attention of the probe queries, summed over those
queries and over all query heads, restricted to the prunable prefix $\mathcal{P}$ and
re-normalized to unit mass. We aggregate over heads by design, so that the resulting distribution
carries no head index and the decision is taken once per layer.

Concentration is the complement of the log-normalized Shannon entropy of
$\tilde{\va}^{(\ell)}$, and stability the Jaccard overlap between the sets of above-uniform
positions at consecutive layers:
\begin{equation}
  \tilde{\va}^{(\ell)} \;\propto\; \sum_{i=N-w+1}^{N} \sum_{h=1}^{H_q}
    A^{(\ell)}_{h,i,\cdot}\Big|_{\mathcal{P}},
  \quad
  C^{(\ell)} = 1 + \frac{\sum_{j} \tilde{a}^{(\ell)}_j \log \tilde{a}^{(\ell)}_j}{\log(N-w_{\mathrm{tr}})},
  \quad
  S^{(\ell)} = \frac{|\vm^{(\ell)} \cap \vm^{(\ell-1)}|}{|\vm^{(\ell)} \cup \vm^{(\ell-1)}|},
  \label{eq:cs}
\end{equation}
where $h$ runs over the layer's $H_q$ query heads and $\vm^{(\ell)}$ marks the positions carrying
more than uniform mass,
$m^{(\ell)}_j = \mathbf{1}[\tilde{a}^{(\ell)}_j > 1/(N{-}w_{\mathrm{tr}})]$. Layer $0$ has no predecessor and so no defined
stability; it is one of the first two layers the method bypasses, and it is excluded from every measurement
of $S^{(\ell)}$ we report. The threshold uses their product,
\begin{equation}
  \tau^{(\ell)} = 1 - \gamma \cdot S^{(\ell)} \cdot C^{(\ell)},
  \label{eq:threshold}
\end{equation}
where the sensitivity $\gamma \in (0,1]$ is the only configured quantity in the threshold:
$S^{(\ell)}$ and $C^{(\ell)}$ are measured at runtime. The user also sets the capacity
$\rho_{\max}$, which bounds the retained count rather than entering \eqref{eq:threshold}. The
sensitivity scales how strongly $\tau^{(\ell)}$ responds to the two signals and fixes the range
they can move it over,
$\tau^{(\ell)} \in [1-\gamma,\, 1]$, with the lower end reached when
$S^{(\ell)}C^{(\ell)} = 1$. A concentrated and stable
layer ($S^{(\ell)}C^{(\ell)} \to 1$) drives $\tau^{(\ell)}$ toward its lower bound $1-\gamma$,
permitting aggressive compression; a layer whose attention is spread out, or one that is peaked
but unstable, drives it toward 1 and retention stays conservative. Instability thus safeguards against premature eviction
rather than acting as an independent reason to compress. One property of $\tilde{\va}^{(\ell)}$ is worth stating here: its mass
is dominated by the first few positions, so $C^{(\ell)}$ is to a large extent reporting
attention-sink mass rather than semantic peakedness. That is what drives $\tau^{(\ell)}$ down,
and Appendix~\ref{app:ablations} measures it. The multiplicative form is heuristic rather than derived; a principled derivation is left to
future work.

\Eqref{eq:threshold} carries \textbf{no explicit depth term}, in contrast to schedules that
allocate by layer index \citep{pyramidkv}. The premise is that none is needed: $S^{(\ell)}$ and
$C^{(\ell)}$ are measured at every layer and both vary with depth, so whatever depth structure the
budget has should follow from the attention the model actually produces rather than from a shape
assumed in advance. A fixed schedule applies one such shape to every model and every prompt, whereas reading the two
signals at runtime permits an input-dependent profile without imposing an explicit depth
schedule. The profile ATP realizes is shaped jointly by $S^{(\ell)}C^{(\ell)}$, Path B's score
distribution and the cap; Section~\ref{analysis_discussion} examines it.

\subsubsection{Path B: Attention Ranking and Token Selection}
\label{sec:path_b}

Path B decides \emph{which} tokens to keep. It produces an ordering of the prunable prefix, to
which $\tau^{(\ell)}$ is applied as a cumulative-mass cutoff. Tokens attended to by recent queries
are likely to be retrieved again \citep{h2o}, so each prefix token is scored by its \emph{largest}
attention weight over the probe queries, scaled by the $L_1$ norm of the corresponding value
vector~\citep{valuematters}. Value scaling demotes tokens that attract attention while carrying a
small-magnitude value vector, attention sinks~\citep{streamingllm} among them.

Under Grouped-Query Attention (GQA)~\citep{gqa} the $H_q$ query heads are partitioned into
$H_{kv}$ groups sharing one set of key and value entries, so the cache is $\mK^{(\ell)},
\mV^{(\ell)} \in \R^{H_{kv} \times N \times d}$ for a per-head dimension $d$. The per-head scores
are collapsed into one vector per layer accordingly: a maximum over the query
heads sharing each KV entry, which keeps a token that any single head attends to strongly,
followed by a mean across KV groups, which acts as a consensus vote. The collapsed vector is
smoothed with an average-pooling kernel and normalized to unit mass
over $\mathcal{P}$.

ATP takes the shortest prefix whose cumulative score
reaches $\tau^{(\ell)}$, capped by $\rho_{\max}$ so that the retained count including the trailing window does not
exceed it. The retained count is also bounded from below by a retention floor $\rho_{\min}$, a fraction of the prunable prefix $\mathcal{P}$. The result is combined with the trailing window to give the retained set
$\mathcal{I}^{(\ell)}$, whose gathered cache $(\mK^{(\ell)}_{\mathcal{I}^{(\ell)}},
\mV^{(\ell)}_{\mathcal{I}^{(\ell)}})$ replaces the full-length one for all decoding steps. The cap
moves the cutoff along the ranking rather than re-selecting: where it binds, the highest-scoring
tokens up to that count survive and the retained score falls short of $\tau^{(\ell)}$. Because the
cap is a fraction of the \emph{full} context, the realized footprint never exceeds
$\rho_{\max}N$ at any layer, so it is bounded by the provisioning of a cap-honoring fixed-budget
method; three of the baselines do not hold to that bound and are flagged where they appear. The
first two layers take the cap directly,
bypassing the initialization region where $S^{(\ell)}$ is undefined or not yet meaningful.

\subsection{Selection Granularity and Serving Compatibility}
\label{sec:gqa_serving}

ATP aggregates attention across heads before computing concentration, stability and
$\tau^{(\ell)}$, and separately aggregates the head-wise salience scores before ranking tokens,
so it produces one retained index set $\mathcal{I}^{(\ell)}$ per layer and prompt, shared by all
KV heads. Applying the cumulative-mass threshold independently to each KV head is possible, but
would generally produce a different retained count for each head, and supporting such a cache
without padding requires ragged storage and variable-length attention, as in
Ada-KV~\citep{adakv}. ATP instead gives every head $|\mathcal{I}^{(\ell)}|$ entries, so the cache
stays the rectangular $H_{kv}\times|\mathcal{I}^{(\ell)}|\times d$ tensor that standard
dense-attention kernels consume. The cap bounds stored K/V positions, not total live GPU allocation: the
controller additionally holds per-layer prefix metadata during prefill (the sorted indices, the
budget distribution and the stability mask), which the measured decode peak includes but the
asymptotic statement does not. We evaluate at batch size one and run no paged-cache or batched
serving experiment, so integration into a production serving stack remains future work; batching
would require per-example thresholds together with padding or variable-length handling, since
$|\mathcal{I}^{(\ell)}|$ differs between prompts. ATP's memory savings become serving capacity
only where decode memory limits batch size, as with long outputs or disaggregated decode
instances; prefill-bound workloads see little change, because none of the evaluated prefill-only
methods shortens prefill. Realizing them also requires that KV memory be allocated on demand at
the retained size, since cap-sized per-layer buffers forfeit the savings below $\rho_{\max}$.

\section{Experimental Setup}
\label{experimental_setup}

\textbf{Models and benchmarks.} We evaluate ATP on four open-weight GQA models:
Llama-3.1-8B-Instruct~\citep{llama3}, Mistral-7B-Instruct-v0.3~\citep{mistral7b}, Qwen3-8B and Qwen3-30B-A3B-Instruct (an FP8 mixture-of-experts
model), both from \citet{qwen3}. We evaluate the performance of each method using two benchmarks: RULER~\citep{ruler} contributes 13 synthetic tasks in four
categories, and LongBench~\citep{longbench} 16 natural
tasks in six categories at mixed context lengths. On RULER, Llama-3.1-8B and Qwen3-30B-A3B are evaluated to
128K, Mistral-7B and Qwen3-8B to 32K, the limit of their context windows. The results sections report the two models evaluated to 128K;
Mistral-7B and Qwen3-8B are reported in Appendix~\ref{app:full_results}.

\textbf{Baselines and the iso-cap protocol.} We compare against the uncompressed cache and six
eviction methods: SnapKV~\citep{snapkv}, PyramidKV~\citep{pyramidkv}, Ada-KV in both its SnapKV
and PyramidKV variants~\citep{adakv}, DynamicKV~\citep{dynamickv} and KeyDiff~\citep{keydiff}.
SnapKV, PyramidKV and DynamicKV have no native GQA path, so we extended each with a
GQA-compatible scoring step that averages attention across the query heads of a KV group before
its own eviction heuristic runs, ensuring every method selects at the same KV granularity; Ada-KV
and KeyDiff support GQA natively and are used unmodified.
All comparisons are made at \emph{iso-cap}: every method is configured with the same nominal
budget $\rho_{\max} \in \{0.5,\, 0.25,\, 0.1\}$, which bounds the worst-case footprint an operator must plan for. For ATP, SnapKV, Ada-SnapKV and KeyDiff that nominal budget is also a hard per-layer
cap. Three baselines do not honor it: PyramidKV, Ada-PyramidKV and DynamicKV conserve the total
budget while exceeding the nominal ceiling in individual layers, so their realized footprint
matches the cap in total but not layer by layer.

\textbf{ATP configuration.} ATP's configuration is detailed in Appendix~\ref{app:impl}; one
configuration per capacity setting produces every ATP number in this paper, and we sweep
$\rho_{\max}$ to match the baselines' provisioning.
The threshold of \eqref{eq:threshold} uses
sensitivity $\gamma = 0.7$, with observation window $w = 32$ and trailing window $w_{\mathrm{tr}} = 128$;
ranking scores are average-pooled with a kernel size of $7$; the retention floor is $\rho_{\min}=0.1$, lowered to 0.05 at $\rho_{\max}=0.1$; and the first two layers take the cap directly. We chose $\gamma$ as the smallest value that brings retention to about $25\%$ on RULER at 128K for both main models (Appendix~\ref{app:ablations}).

\begin{figure}[!htb]
\begin{center}
\includegraphics[width=\linewidth]{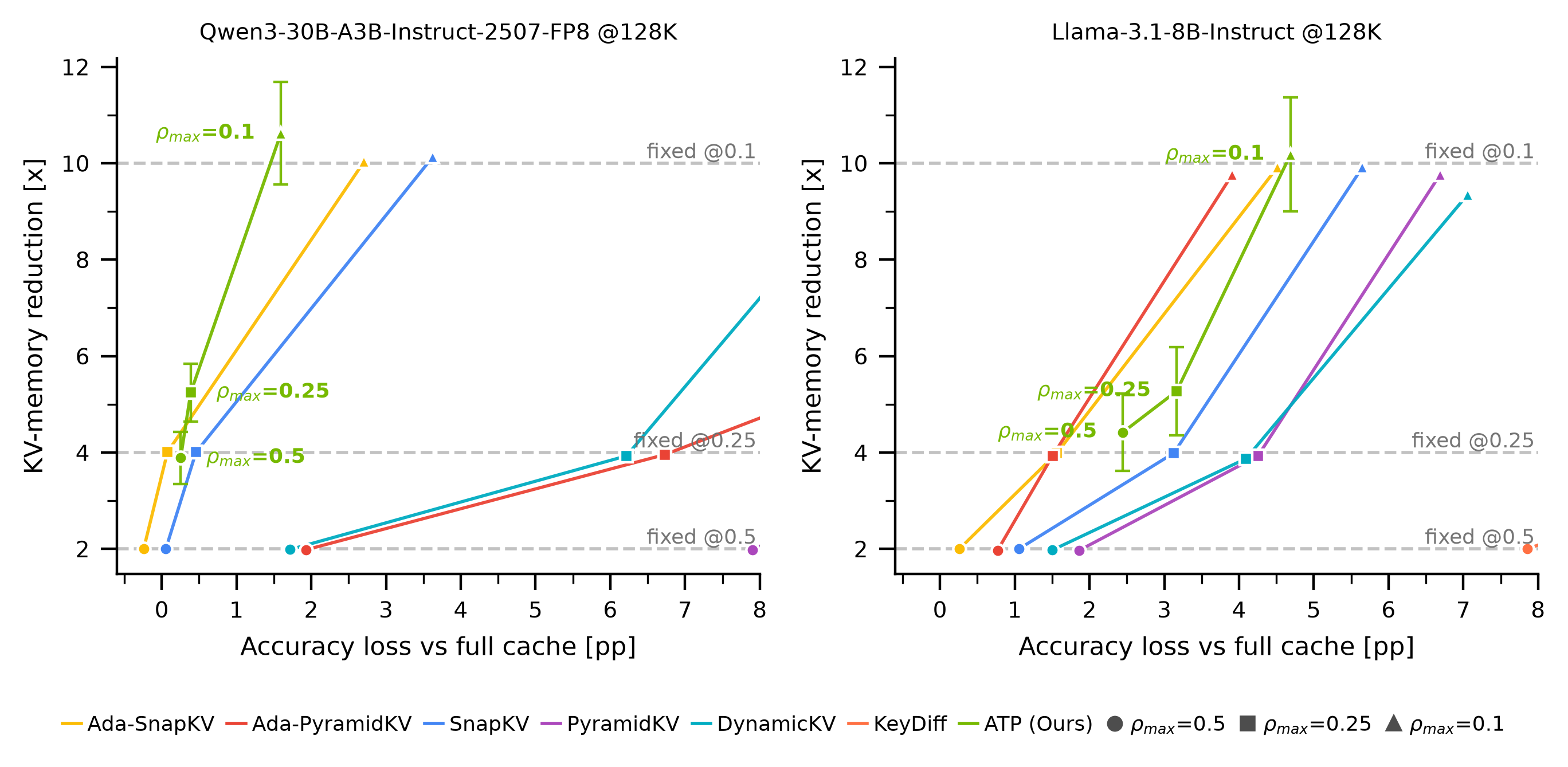}
\end{center}
\caption{KV-memory reduction against accuracy loss on RULER at 128K, over the three nominal
budgets. Bars on ATP give $\pm1$
standard deviation across the benchmark samples described in Appendix~\ref{app:bench}. Points falling outside the displayed accuracy range are omitted.}
\label{fig:frontier}
\end{figure}

\section{Results}
\label{results}

\subsection{Accuracy and Memory under a Fixed Provisioning Cap}
\label{sec:r_frontier}
\label{sec:r_accuracy}
\label{sec:r_longbench}
As shown in Figure~\ref{fig:frontier}, ATP reclaims more KV memory than every fixed-budget
baseline given the same provisioning, at all three budgets and on both models. The figure plots
accuracy loss against \emph{KV-memory reduction},
$(M_{\mathrm{full}} - W)/(M_{\mathrm{method}} - W)$, where $M$ is the decode peak and $W$ the
model weights, on RULER at 128K. A method that spends its whole provision measures
approximately $1/\rho_{\max}$, so once the budget is chosen its position on that axis is
settled. ATP's is not. Its retained size is an output of the prompt, which makes $\rho_{\max}$ a
ceiling rather than a budget: at $\rho_{\max}=0.5$ it keeps about a quarter of the context, half
of what it is allowed, and measures roughly twice the reduction of a fixed-budget method, at a
$0.25$-point loss on Qwen3-30B-A3B and $2.45$ points on Llama-3.1-8B.

Table~\ref{tab:ruler_overall_qwen3_30b_0_1} reports accuracy at $\rho_{\max}=0.1$, where ATP
has the highest accuracy among the evaluated eviction methods at every reported length from 32K
to 128K on RULER. Compared at matched realized retention rather than at matched capacity, ATP is
comparable overall on Qwen3-30B-A3B, with its relative standing improving as the cap tightens,
and behind the strongest fixed baseline on Llama-3.1-8B (Appendix~\ref{app:extra_analysis});
Appendix~\ref{app:ruler} reports the detailed results.

LongBench provides the corresponding comparison. At $\rho_{\max}=0.5$ ATP
stays within one point of the full cache on all four models while retaining $24.5$--$28.6\%$ of
it, roughly a quarter of the context against the $50\%$ a cap-filling method spends by
construction. Table~\ref{tab:lb_main} gives the per-method detail on Qwen3-30B-A3B at all three
caps. Appendix~\ref{app:longbench} reports detailed results for all four models.

\begin{figure}[!htb]
\begin{minipage}[t]{0.44\textwidth}
\vspace{0pt}
\captionof{table}{RULER results for Qwen3-30B-A3B at $\rho_{\max}=0.1$ across different context lengths.}
\label{tab:ruler_overall_qwen3_30b_0_1}
\centering
\scriptsize
\input{tables/ruler_overall_qwen3_30b_cap0_1.tex}
\end{minipage}\hfill
\begin{minipage}[t]{0.54\textwidth}
\vspace{0pt}
\captionof{table}{LongBench results for Qwen3-30B-A3B at the three provisioning caps. \emph{KV ret.}: realized KV retention.}
\label{tab:lb_main}
\centering
\scriptsize
\setlength{\tabcolsep}{3pt}%
\begin{tabular}{lrrrrrr}
\toprule
& \multicolumn{2}{c}{$\rho_{\max}{=}0.5$} & \multicolumn{2}{c}{$\rho_{\max}{=}0.25$}
& \multicolumn{2}{c}{$\rho_{\max}{=}0.1$} \\
\cmidrule(lr){2-3} \cmidrule(lr){4-5} \cmidrule(lr){6-7}
Method & Avg. & KV ret. & Avg. & KV ret. & Avg. & KV ret. \\
\midrule
Full Cache & 51.83 & 100\% & 51.83 & 100\% & 51.83 & 100\% \\
\midrule
Ada-SnapKV & 51.62 & 50\% & 51.13 & 25\% & 50.01 & 10\% \\
Ada-PyramidKV & 50.36 & 50\% & 49.22 & 25\% & 47.40 & 10\% \\
SnapKV & 51.54 & 50\% & 51.18 & 25\% & 49.94 & 10\% \\
PyramidKV & 50.82 & 50\% & 49.97 & 25\% & 48.59 & 10\% \\
DynamicKV & 51.65 & 50\% & 50.97 & 25\% & 49.92 & 10\% \\
KeyDiff & 48.95 & 50\% & 43.13 & 25\% & 31.73 & 10\% \\
\textbf{ATP (ours)} & 51.01 & \textbf{25.1\%} & 50.76 & \textbf{19.0\%} & 49.39 & \textbf{9.4\%} \\
\bottomrule
\end{tabular}
\end{minipage}
\end{figure}

\subsection{Inference Efficiency}
\label{sec:r_systems}

All timings are measured on a single NVIDIA H100 80GB GPU at batch size one, on RULER samples,
using the Hugging Face implementation~\citep{huggingface} (Appendix~\ref{app:bench}).

\textbf{ATP's overhead on prefill is small} in the measured single-request setting, with no
prefix reuse. None of the evaluated methods shortens time-to-first-token, since all of them evict
after full-length prefill attention. At 128K on Qwen3-30B-A3B that overhead measures $1.3\%$ ($31.85$\,s against the
full cache's $31.43$\,s); Appendix~\ref{app:bench} gives the baseline prefill times.

\begin{figure}[!htb]
\centering
\includegraphics[width=0.9\linewidth]{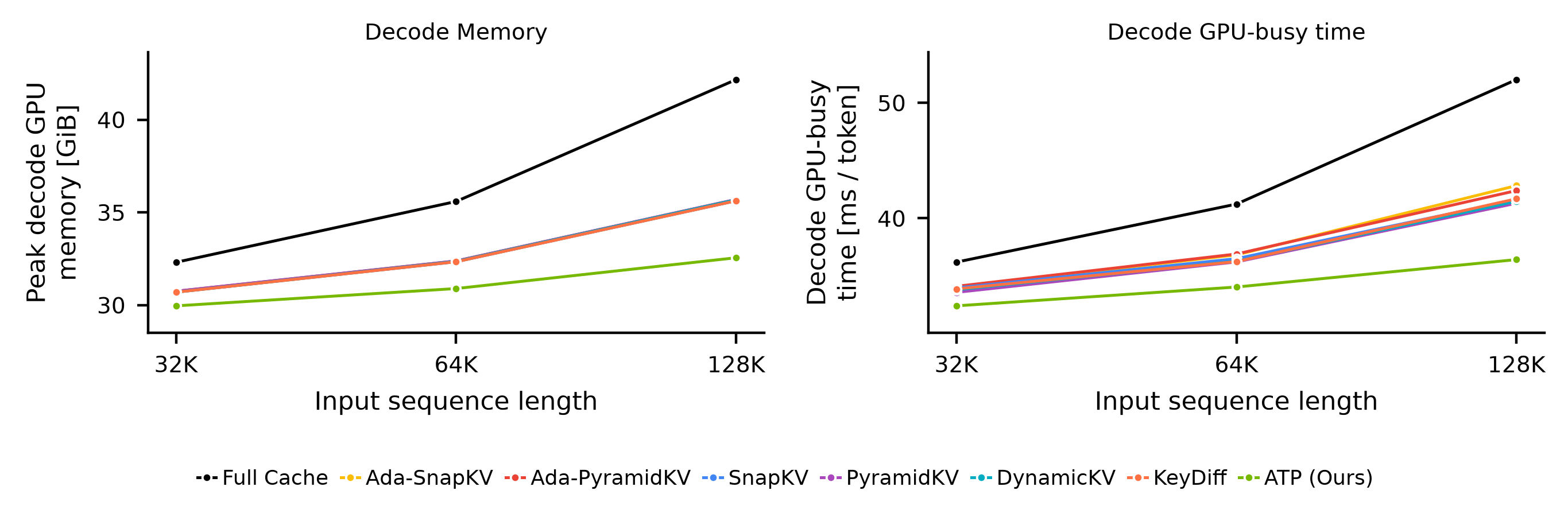}
\caption{Peak decode GPU memory (left) and decode GPU-busy time (right) against input length on
Qwen3-30B-A3B at $\rho_{\max}=0.5$.}
\label{fig:efficiency}
\end{figure}

\textbf{Decode memory falls with the cache.} The left panel of Figure~\ref{fig:efficiency} reports
the absolute peak GPU memory during decoding on Qwen3-30B-A3B, \emph{model weights included}, so
the KV-memory reductions of Section~\ref{sec:r_frontier} are not the ratio of these totals. ATP's
margin over the fixed methods widens with input length as KV becomes a larger share of the
footprint: at 128K it cuts that peak by $22.8\%$ against the full cache, whereas the best fixed
method at the same budget cuts it by $15.5\%$.

\textbf{Less decode work follows from the smaller cache.} The right panel reports
\emph{decode GPU-busy time}: the device time occupied per generated token. In this runtime the wall-clock interval between tokens is dominated by
host-side dispatch, which hides the attention work the eviction rule changes. Appendix~\ref{app:bench} provides the full analysis. ATP occupies the least device time of the methods compared at every
length, and the margin over the full cache grows with length.

\section{Analysis and Discussion}
\label{analysis_discussion}
\subsection{Per-Task Behavior}
\label{sec:a_adaptive}
\label{sec:a_failures}

\begin{figure}[!htb]
\centering
\includegraphics[width=0.58\textwidth]{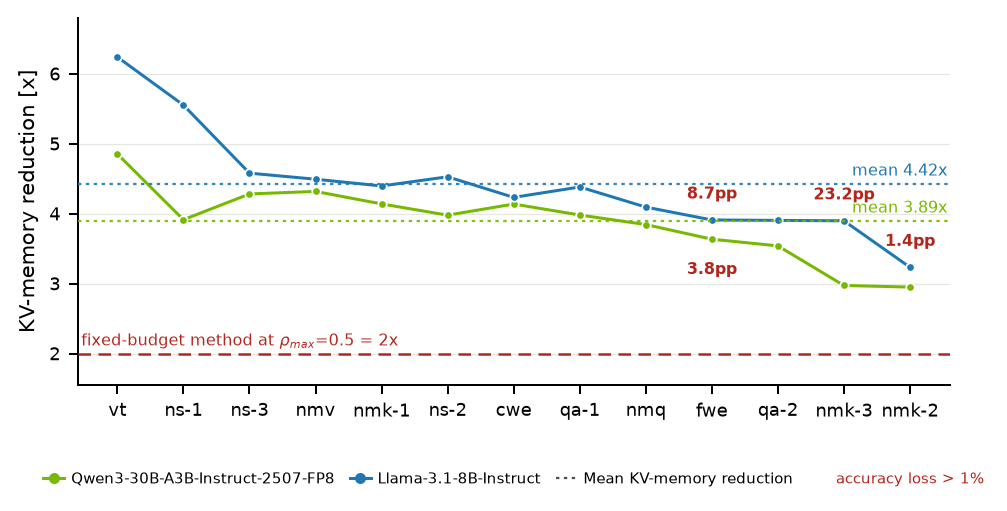}
\caption{Per-task KV-memory reduction, RULER 128K at $\rho_{\max}=0.5$.}
\label{fig:per_task_gain}
\end{figure}

Figure~\ref{fig:per_task_gain} resolves the KV-memory reduction into per-task components, on RULER at 128K
and $\rho_{\max}=0.5$. Every task lies above the nominal fixed-budget value, and the reduction varies by a factor of $1.93$ across
tasks on Llama-3.1-8B and $1.64$ on Qwen3-30B-A3B. The ordering is consistent across the two
models, variable tracking at the lowest retention and multi-key needles at the highest, which
suggests a task-dependent component common to both. Llama-3.1-8B's accuracy loss is concentrated on one task,
\texttt{niah\_multikey\_3}; excluding it brings the benchmark within one point of the full cache while the
KV-memory reduction does not decrease, since that task is the cache-hungry one. We report the
full-benchmark numbers throughout. Appendix~\ref{app:extra_analysis} gives the exclusion
arithmetic, the evidence that this is a ranking rather than a budget failure, the same exercise on
Qwen3-30B-A3B, and an iso-retention comparison.

\subsection{Ablations}
\label{sec:a_ablations}

Appendix~\ref{app:ablations} reports additional ablations. Here we summarize the three
most relevant to ATP's design, all evaluated on RULER at 128K and $\rho_{\max}=0.5$.

\textbf{Concentration alone over-compresses.} Replacing $S^{(\ell)}C^{(\ell)}$ by $C^{(\ell)}$ in
\eqref{eq:threshold}, with every other setting fixed, makes the rule select a far smaller budget
under the same cap. At the shared $\gamma$, removing stability reduces adapted-layer retention
from $22.8\%$ to $5.8\%$ on Llama-3.1-8B and increases the accuracy loss from $2.40$ to $8.38$
points. These retention figures are means over the adapted layers only and are not comparable
with the whole-stack figures reported elsewhere; both arms run with the retention floor removed,
so that the threshold rather than a clamp sets retention. Qwen3-30B-A3B shows the same direction
at a larger magnitude, but its floor-free reference arm is itself degraded, so we draw the
conclusion from Llama-3.1-8B (Appendix~\ref{app:ablations}).

\textbf{Role of the provisioning cap.} Removing the ceiling by setting $\rho_{\max}=1$ raises
total retention from $24.9\%$ to $28.2\%$ and changes the accuracy loss from $2.45$ to $2.39$
points, almost all of the retention change coming from the two bypassed layers. Retention in the
layers ATP controls barely moves: the threshold sets their budgets, and the cap supplies the
worst-case footprint guarantee.

\textbf{Sensitivity.} Sweeping $\gamma$ over $\{0.4,0.5,0.7,0.8\}$ moves retention strictly
monotonically on both models, while accuracy is monotone on Llama-3.1-8B ($1.64$ to $2.73$ points)
and flat within $0.15$ points on Qwen3-30B-A3B (Table~\ref{tab:gamma_sweep}). We use
$\gamma = 0.7$, the smallest swept value that brings retention to approximately one quarter of the
context on both models at $\rho_{\max}=0.5$; the sweep exposes an accuracy--retention trade-off
rather than a setting with an optimum to locate.

\section{Limitations}
\label{limitations}

ATP evicts once, at each layer during prefill, and that choice bounds what our results claim. Because
decode keys and values are appended uncompressed, the saving decays as generation lengthens, and
our benchmarks generate at most a few hundred tokens. That same pass compresses using the
prompt-end window, often containing the question in our evaluation prompts, and then discards the uncompressed KV, so the
compressed cache is specific to that question and ATP as implemented does not support prefix
caching. The rule itself does not require that window, however: scoring the context alone would
make the retained set question-agnostic and so reusable across questions, and we have not
evaluated that variant. The memory this frees turns into serving capacity
only where decode memory limits batch size, as with long outputs or disaggregated decode, and
since every measurement is at batch size one with no paged cache, that step is argued rather
than shown. Nor does the advantage survive every protocol: compared at matched realized retention
rather than at matched capacity, ATP does not lead on the 128K models, trailing the strongest
fixed baseline by $0.70$--$0.93$ points on Llama-3.1-8B (Appendix~\ref{app:extra_analysis}).

\section{Conclusion}
\label{conclusions}

A KV budget is normally committed before the prompt is seen, so a ceiling chosen for the worst
case is paid on every request. ATP turns a fixed KV cache cap into an input-dependent allocation. Using prefill attention concentration and adjacent-layer stability, it sets a cumulative-mass target for each layer and prompt while preserving a hard capacity bound and rectangular cache layout. Under equal provisioning, ATP retains substantially less than cap-filling methods at a $50\%$ budget cap, remaining within one point of the full cache on LongBench across four models and reaching near-full-cache accuracy on Qwen3-30B-A3B at RULER 128K. The current implementation realizes these savings during decode; translating them into serving throughput requires integration with a paged or disaggregated serving stack.

\bibliography{iclr2027_conference}
\bibliographystyle{plainnat}

\appendix
\section{Appendix}

\setcounter{topnumber}{4}
\setcounter{bottomnumber}{3}
\setcounter{totalnumber}{6}
\renewcommand{\topfraction}{0.95}
\renewcommand{\bottomfraction}{0.7}
\renewcommand{\textfraction}{0.05}
\renewcommand{\floatpagefraction}{0.6}
\makeatletter
\setlength{\@fptop}{0pt}
\setlength{\@fpsep}{10pt plus 1fil}
\setlength{\@fpbot}{0pt plus 1fil}
\makeatother
\subsection{Per-Layer Attention Dynamics}
\label{app:attn_dynamics}

This section gives the measurements behind the three observations of
Section~\ref{sec:attn_dynamics} on all four models, and traces them through to the budget ATP
realizes. Both statistics are computed from the budget-path distribution $\tilde{\va}^{(\ell)}$ of
\eqref{eq:cs}, over the $N-w_{\mathrm{tr}}$ prefix positions that exclude the trailing window, and
both lie in $[0,1]$.

\begin{figure}[tp]
\begin{center}
\includegraphics[width=0.95\linewidth,height=0.42\textheight,keepaspectratio]{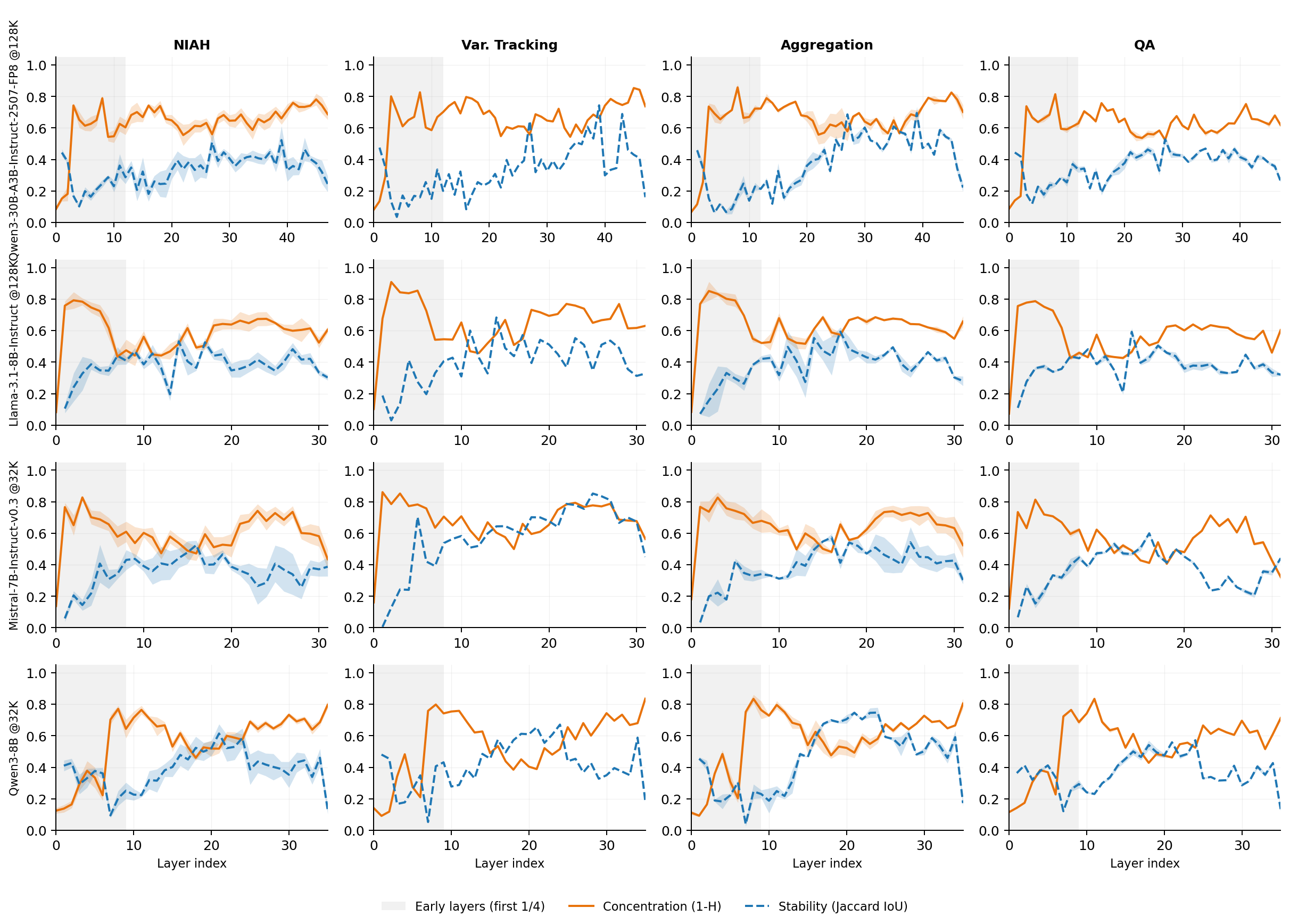}
\end{center}
\caption{Per-layer concentration $C^{(\ell)}$ (solid) and inter-layer stability $S^{(\ell)}$
(dashed) for all four models, grouped by RULER category. Each curve averages the per-layer task
means in a category and the band is one standard deviation across those task means; the shaded
region marks the first quarter of the layer stack.}
\label{fig:attn_dynamics_ruler}
\end{figure}

\paragraph{Where the two signals separate.}
On Llama-3.1-8B and Mistral-7B the separation is widest through the shaded first quarter of the
stack (Figure~\ref{fig:attn_dynamics_ruler}): the model has committed to attending narrowly
without yet having committed to \emph{what} it attends to, so concentration there carries almost
no depth information and a rule driven by entropy alone would license compressing an early layer
as aggressively as a deep one. It is also where the low $S^{(\ell)}$ holds $\tau^{(\ell)}$ near $1$
and ATP retains the most. Past that region the gap narrows, the product $S^{(\ell)}C^{(\ell)}$ in
\eqref{eq:threshold} is largest and $\tau^{(\ell)}$ is driven toward $1-\gamma$. The figure reports
depth profiles alone, so it cannot say what evicting those early layers would cost in accuracy:
the entropy-only ablation of Appendix~\ref{app:ablations} drops $S^{(\ell)}$ and so compresses the
early layers as hard as the deep ones, but it changes the controller at every adapted layer rather
than only the early ones, so its layer profile and accuracy loss are consistent with this reading
without isolating it.

\begin{figure}[tp]
\begin{center}
\includegraphics[width=0.95\linewidth,height=0.42\textheight,keepaspectratio]{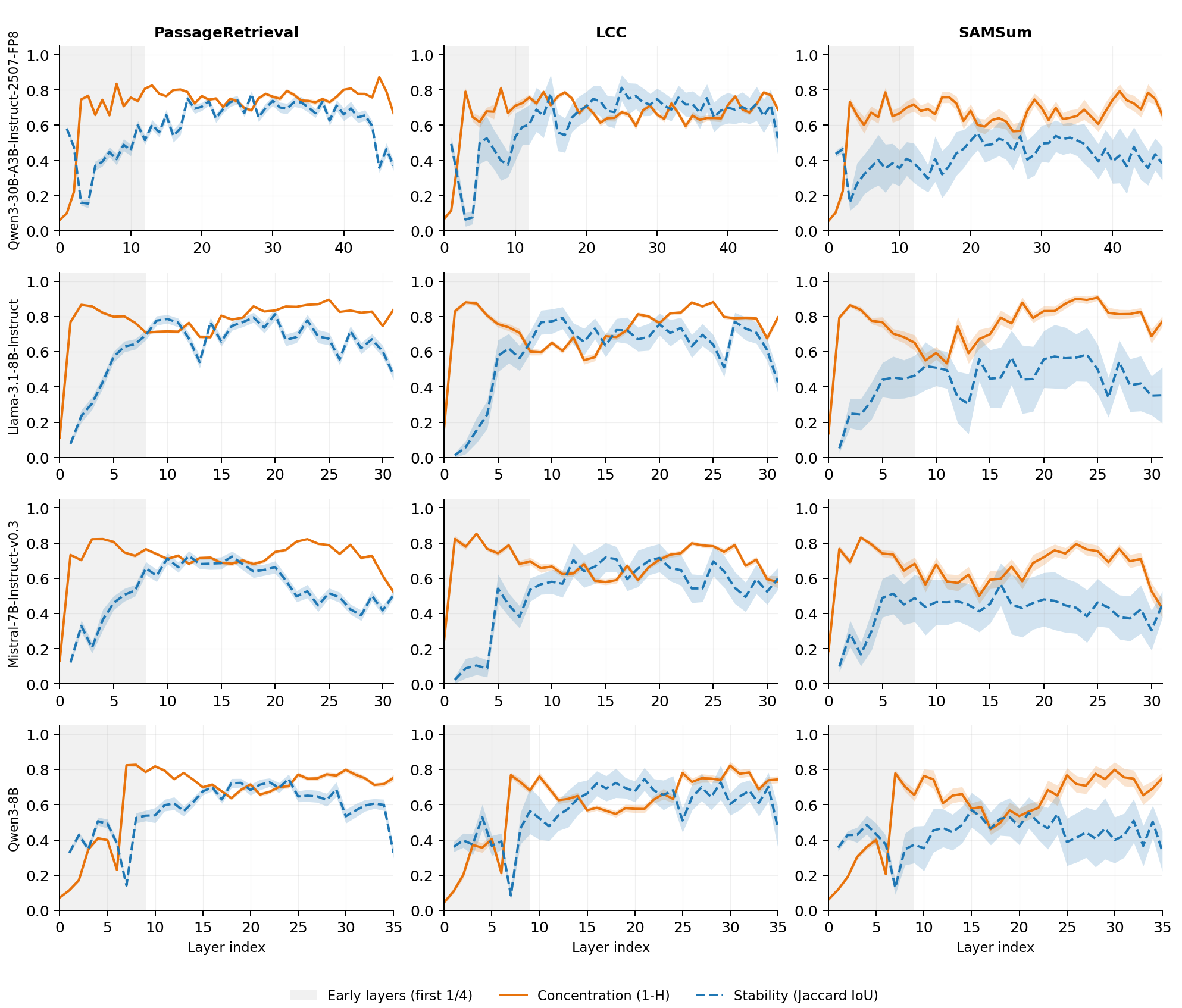}
\end{center}
\caption{Per-layer concentration $C^{(\ell)}$ (solid) and inter-layer stability $S^{(\ell)}$
(dashed) for all four models on three LongBench tasks: passage retrieval, code completion (LCC)
and dialogue summarization (SAMSum). Rows are models, columns tasks; the
band is one standard deviation across the task's samples.}
\label{fig:attn_dynamics_lb}
\end{figure}

\paragraph{Neither the depth shape nor the level is universal.}
Qwen3-30B-A3B rises as quickly as the two models above but varies more widely, and Qwen3-8B stays
between $0.1$ and $0.4$ through roughly the first six layers before rising: the rise of stability
is common to all four, the ordering of the two signals is not (quantified in
Appendix~\ref{sec:a_signals}).

\paragraph{What the level depends on, and what it does not.}
Comparing Figures~\ref{fig:attn_dynamics_ruler} and~\ref{fig:attn_dynamics_lb}, the depth shape
is the same on synthetic and on natural inputs --- concentration high within the first few layers,
stability low and rising through the early region, and $S^{(\ell)} < C^{(\ell)}$ almost everywhere
--- while the level at which stability settles is not. Averaged over the layers above the early region,
stability reaches $0.587$--$0.694$ on LongBench passage retrieval and code completion across the
four models, against $0.359$--$0.522$ for every RULER category except Mistral-7B's variable
tracking ($0.660$). LongBench dialogue summarization is the exception in the other direction, at
$0.441$--$0.471$, inside the RULER band. Concentration separates far less, $0.653$--$0.797$
against $0.538$--$0.688$, and is comparatively similar across tasks throughout. These examples suggest that
what moves the level is the character of the task rather than whether the input is synthetic or
natural, and since the two signals combine multiplicatively that spread produces different
retention profiles for different tasks under the same hyperparameters.

\begin{figure}[tb]
\begin{center}
\includegraphics[width=0.95\linewidth]{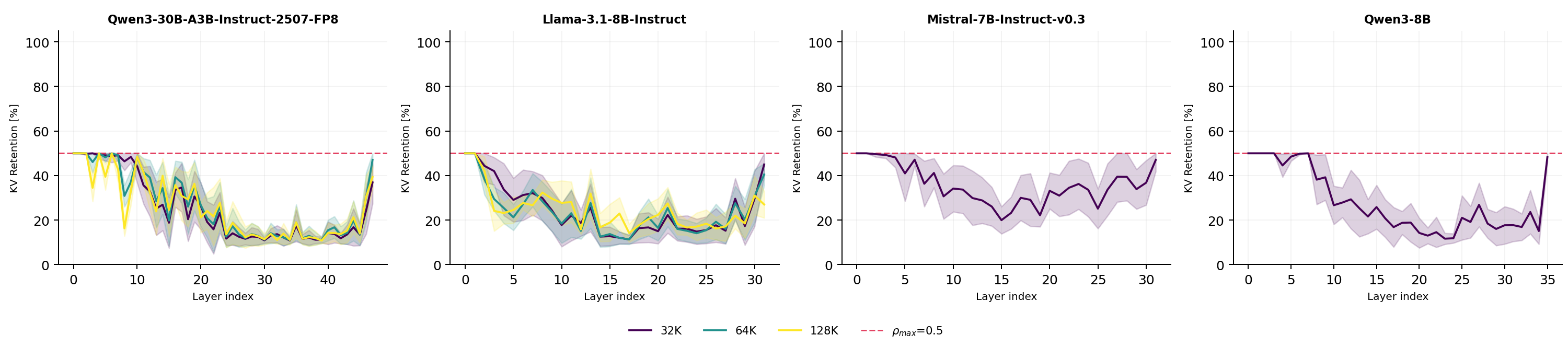}
\end{center}
\caption{Per-layer KV retention under ATP at cap $50\%$, averaged over the RULER tasks.}
\label{fig:retention_per_layer}
\end{figure}

\paragraph{The signals propagate into the realized budget.}
Figure~\ref{fig:retention_per_layer} closes the loop. Retention falls steeply out of the early
layers as stability climbs and then stays in a narrow band, but neither end is governed by the
threshold alone: the first layers sit flat against the cap, which binds before the threshold does,
and the final layer rebounds with the drop in stability at the right-hand edge of every panel of
Figure~\ref{fig:attn_dynamics_ruler}. The profile follows from the measured dynamics rather than
from a schedule, which is what distinguishes it from a depth prior producing the same shape by
assumption. Only Qwen3-30B-A3B and Llama-3.1-8B have three lengths to compare, and their
profiles lie close together: between 32K and 128K the mean rate moves within $1.3$ points on both,
and not monotonically. That is a statement about the \emph{rate} alone. Retention is a fraction of
the context, so a rate that holds fixed means the retained cache grows in proportion --- a quarter
of 128K is four times a quarter of 32K --- and the deep-layer plateau near $\rho_{\min}$ overlaps
across lengths by construction, the floor being a fraction as well. Over the lengths we measure
the rate shows no systematic trend with length, but it is not constant either: from 16K to 32K it
rises by $2.0$ points on Qwen3-8B and $4.4$ on Mistral-7B. ATP's adaptivity is demonstrated across
tasks and layers.

\subsection{Implementation Details}
\label{app:impl}

\paragraph{ATP parameters.}
Table~\ref{tab:atp_params} collects the parameters that carry a numeric value. $\rho_{\max}$ is
varied to match the provisioning of the baselines. The remaining settings are choices of
aggregation rather than values and are stated where they are used in
Section~\ref{sec:atp_module}.

\begin{table}[h]
\caption{ATP parameters, notation, and values. The observation window $w$ (query positions probed to measure a layer) and the trailing window
$w_{\mathrm{tr}}$ (tokens retained unconditionally) are distinct quantities, and
$w_{\mathrm{tr}} \geq w$.}
\label{tab:atp_params}
\begin{center}
\small
\begin{tabular}{@{}l l l p{0.40\textwidth}@{}}
\toprule
\textbf{Parameter} & \textbf{Notation} & \textbf{Value} & \textbf{Role} \\
\midrule
Provisioning cap   & $\rho_{\max}$ & $\{0.5,\, 0.25,\, 0.1\}$ & per-layer ceiling, as a fraction of the full context \\
Sensitivity        & $\gamma$      & $0.7$  & scales the response of $\tau^{(\ell)}$ to $S^{(\ell)}C^{(\ell)}$ \\
Retention floor    & $\rho_{\min}$ & $0.10$\textsuperscript{\textdagger} & lower bound on the retained fraction of the prunable prefix \\
Observation window & $w$           & $32$   & probe queries used to measure the layer \\
Trailing window    & $w_{\mathrm{tr}}$ & $128$ & trailing tokens always kept \\
Bypassed layers    & $\ell_{\text{skip}}$ & $2$ & first layers taking the cap directly \\
Pooling kernel     & ---           & $7$    & average-pooling width on the ranking scores \\
\bottomrule
\end{tabular}

\vspace{3pt}
\begin{minipage}{\linewidth}
\footnotesize \textsuperscript{\textdagger}The floor is $0.05$ at $\rho_{\max}=0.1$, since a
floor equal to the ceiling would pin every layer at the cap and reduce the method to a fixed
budget.
\end{minipage}
\end{center}
\end{table}

\paragraph{Thinking suppression on Qwen3-8B.}
Qwen3-8B emits chain-of-thought before its answer, which both scorers would otherwise read as the
prediction, so we suppress it: RULER bypasses the tokenizer's chat-template call and takes a
template with an empty think block pre-filled, and LongBench passes
\texttt{enable\_thinking=False}. No other model needs this.

\subsection{Benchmark Protocol}
\label{app:bench}

Timings in Section~\ref{sec:r_systems} come from a single NVIDIA H100 80GB HBM3 GPU at batch size
one using the Hugging Face generation runtime, as the mean over the thirteen RULER tasks at ten
samples per task.

\paragraph{Prefill times.}
Table~\ref{tab:prefill} gives the mean time-to-first-token for every arm at $\rho_{\max}=0.5$,
the baseline figures behind the overhead quoted in Section~\ref{sec:r_systems}. The
attention-score methods all sit within $3\%$ of the full cache at every length: each of them
evicts after full-length prefill attention, so what they add is a scoring pass over an
observation window, and ATP's extra entropy and Jaccard terms are of the same order. KeyDiff is
the exception, at $1.40$--$1.83\times$ the full-cache prefill. Its score is not read from a
short window but recomputed over a working set that is walked across the whole prefix in blocks,
which at 128K is roughly a thousand sequential steps per layer.

\begin{table}[h]
\caption{Mean time-to-first-token (s) on Qwen3-30B-A3B at $\rho_{\max}=0.5$, over the $130$
benchmark samples at each length. No method shortens prefill, since all of them evict after
full-length prefill attention.}
\label{tab:prefill}
\begin{center}
\small
\begin{tabular}{lrrr}
\toprule
\textbf{Method} & 32K & 64K & 128K \\
\midrule
Full Cache & 6.41 & 11.68 & 31.43 \\
\midrule
Ada-SnapKV & 6.54 & 12.01 & 32.17 \\
Ada-PyramidKV & 6.49 & 12.02 & 32.38 \\
SnapKV & 6.41 & 11.76 & 31.67 \\
PyramidKV & 6.42 & 11.75 & 31.59 \\
DynamicKV & 6.64 & 12.15 & 32.35 \\
KeyDiff & 8.99 & 19.58 & 57.50 \\
\textbf{ATP (ours)} & 6.58 & 11.96 & 31.85 \\
\bottomrule
\end{tabular}
\end{center}
\end{table}

Accuracy and realized retention are measured over the full RULER evaluation set, $500$ samples per
task and $6500$ per sequence length. Throughput and memory come from a separate campaign over a
stratified subset of $130$ samples per sequence length: ten drawn at random from each of the
thirteen tasks, so the subset carries the task composition of the evaluation set while remaining
small enough to profile, the profiled decode pass being far too expensive to run on $6500$ inputs
per length. That subset is \emph{shared across all four models}. The two campaigns therefore draw
on different samples, which does not weaken either axis of Figure~\ref{fig:frontier}: within a
model and a nominal length every arm is measured on identical inputs, so accuracy is compared
against the full cache on one set and memory against the full cache on the other, each like for
like. The step we avoid is the cross-campaign one: we report retention from the evaluation runs
throughout, and the reduction and the retention we report are measured on different sample sets,
so neither is a reproduction of the other.

Two choices determine what the numbers mean. First, the runs use \emph{real RULER inputs} rather
than randomly generated token sequences of the same length. ATP's retained count is a function of
the attention its input induces. A synthetic stream would still produce varying attention
statistics, but those variations would not represent meaningful prompt demand, so real inputs are
necessary to evaluate semantically relevant input-dependent sizing. A fixed-budget method's
selections and accuracy would also change, but its retained count would not. Second, every method, including the full
cache, is routed through the same direct FlashAttention-2~\citep{flashattention2} path, because Ada-KV otherwise calls a
fused variable-length kernel directly and avoids a dispatch overhead the others pay by the Hugging
Face wrapper. That equalizes the attention implementation rather than isolating the retained
count: scoring, selection and storage costs still differ between methods, and Ada-KV's cache
update differs as well, which motivates the following analysis.

\begin{figure}[tb]
\begin{center}
\includegraphics[width=\linewidth]{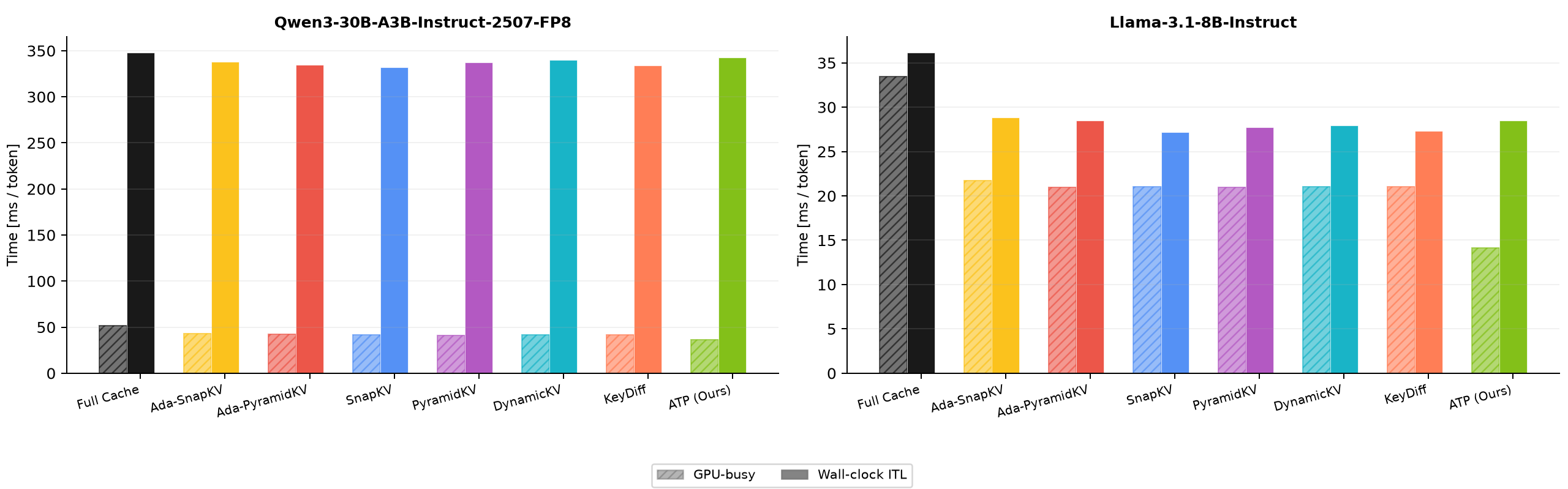}
\end{center}
\caption{Decode GPU-busy time (hatched) against wall-clock inter-token latency (solid) at 128K
and $\rho_{\max}=0.5$. The gap between the two bars is host overhead. On Qwen3-30B-A3B it inverts
the ordering: ATP occupies the least device time of any arm and yet sits at the top of the
wall-clock group.}
\label{fig:itl_host_overhead}
\end{figure}

\paragraph{Why device time rather than wall-clock latency.}
Decode figures are \emph{occupied device time}, the sum of per-kernel device time from the
profiler. Wall-clock inter-token latency under this runtime measures the harness rather than
the method. The consequence is not added noise but a wrong ordering
(Figure~\ref{fig:itl_host_overhead}): ATP occupies the least device time of any arm and still
reports approximately the same wall-clock ITL as all methods. Ada-KV makes this worse than a
uniform offset --- beyond the attention path equalized above, it alone keeps a ragged per-head
budget in a flattened cache with its own update kernel, so a wall-clock number charges it and
ATP for different host-side overheads layered on different device work. Device time compares
the one thing every arm genuinely does on the GPU, so it is apples-to-apples across both
pipelines. This is a limitation of the harness, not a claim about serving: in
vLLM~\citep{efficient_memory_management} or TensorRT-LLM~\citep{tensorrtllm}, CUDA graphs and a
fused expert path remove most of the host overhead. We have not run that experiment, and we do
not claim that a production stack would reproduce this ordering: different kernels and scheduling
could change it. For the same reason we do not evaluate serving capacity or batched throughput
empirically --- every measurement is at batch size one, with no paged cache and no
batched-serving arm, and the global memory peak is dominated by prefill activations that eviction
does not touch. The capacity argument elsewhere in the paper is conditional on that work.

\subsection{Ablations}
\label{app:ablations}

Unless we say otherwise, every measurement below is on RULER at 128K with $\rho_{\max}=0.5$, on
the two models we evaluate to that length.

\paragraph{Removing stability: the floor-free comparison.}
This arm replaces the product $S^{(\ell)}C^{(\ell)}$ in \eqref{eq:threshold} with $C^{(\ell)}$
alone and leaves everything else untouched. Run at the shipped settings it tells us very little.
Since $\gamma=0.7$ was chosen for the product, it is far too aggressive for concentration on its
own, and the entropy-only rule sits on the retention floor in $77\%$ of layer--task cells, so what
one ends up measuring is the clamp rather than the rule. We therefore switch the floor off in \emph{both} arms, which
leaves the threshold as the only thing setting retention. Table~\ref{tab:stability_ablation} reports the three arms.

\begin{table}[h]
\caption{Removing stability from \eqref{eq:threshold}, on RULER at 128K and $\rho_{\max}=0.5$.
$\Delta$ is the accuracy difference against the full cache, in points; \emph{ret.} is realized KV
retention (\%), averaged over the adapted layers and excluding the two bypassed ones. The top row
is the shipped configuration; the lower two have the retention floor switched off so that the
threshold, rather than the clamp, sets retention.}
\label{tab:stability_ablation}
\begin{center}
\small
\begin{tabular}{lcccc}
\toprule
& \multicolumn{2}{c}{Llama-3.1-8B} & \multicolumn{2}{c}{Qwen3-30B-A3B} \\
\cmidrule(lr){2-3} \cmidrule(lr){4-5}
\textbf{Arm} & $\Delta$ & ret. & $\Delta$ & ret. \\
\midrule
$S^{(\ell)}C^{(\ell)}$, floor $0.10$ (shipped) & $-2.45$ & $23.2$ & $-0.25$ & $24.6$ \\
$S^{(\ell)}C^{(\ell)}$, floor $0$              & $-2.40$ & $22.8$ & $-6.88$ & $23.1$ \\
$C^{(\ell)}$ only, floor $0$                   & $-8.38$ & $5.8$  & $-47.32$ & $4.3$ \\
\bottomrule
\end{tabular}
\end{center}
\end{table}

With the floor out of the way, the entropy-only rule picks a budget four to five times smaller
under the same cap, and loses accuracy accordingly. This supports the narrower conclusion that at
the shared $\gamma$ concentration alone over-compresses; it is not a matched-retention comparison
and says nothing about which tokens either rule selects.

\paragraph{The retention floor.} The two $S^{(\ell)}C^{(\ell)}$ rows of
Table~\ref{tab:stability_ablation} differ only in the floor, and the two models disagree about it.
Llama-3.1-8B is unaffected ($-2.40$ against $-2.45$, with all thirteen tasks within $0.5$ points),
while Qwen3-30B-A3B loses $6.63$ points, almost all of it in \texttt{vt}, which falls from $100.0$
to $30.1$. Retention moves by under two points in both cases, so what the floor changes is which
layers are clipped rather than the total budget. The consequence for the comparison above is that
Qwen3-30B-A3B's floor-free reference arm is itself degraded, which is why the entropy-only result
is clean on Llama-3.1-8B and only corroborative on Qwen3-30B-A3B.

\paragraph{The threshold without a cap.}
Setting $\rho_{\max}=1$ removes the ceiling and leaves the threshold alone to set retention on the
adapted layers. On Llama-3.1-8B that arm lands at $28.2\%$ retention for a $2.39$-point loss,
against $24.9\%$ and $2.45$ points with the cap in place, so at this operating point the ceiling
is not what produces the compression. Roughly $3.1$ of those $3.3$ retention points come
mechanically from the two bypassed layers, which retain the full cache once the cap is gone, so
retention in the layers ATP controls barely moves. The cap earns its place for a different reason: without it
nothing bounds the worst-case footprint, and the worst case is what a serving system has to
provision for.

\begin{table}[h]
\caption{Effect of the sensitivity $\gamma$ on RULER at 128K and $\rho_{\max}=0.5$, as accuracy
(\%), its difference against the full cache, and realized KV retention (\%). $\gamma$ is the only
setting that varies; all arms are the shipped configuration. The adopted value is in bold.}
\label{tab:gamma_sweep}
\begin{center}
\small
\begin{tabular}{lccc@{\hskip 2em}ccc}
\toprule
& \multicolumn{3}{c}{Llama-3.1-8B} & \multicolumn{3}{c}{Qwen3-30B-A3B} \\
\cmidrule(lr){2-4} \cmidrule(lr){5-7}
$\gamma$ & Acc. & $\Delta$ & ret. & Acc. & $\Delta$ & ret. \\
\midrule
$0.4$          & $72.67$ & $-1.64$ & $34.9$ & $87.09$ & $-0.15$ & $33.6$ \\
$0.5$          & $72.53$ & $-1.78$ & $30.9$ & $86.95$ & $-0.30$ & $30.4$ \\
$\mathbf{0.7}$ & $71.86$ & $-2.45$ & $24.9$ & $86.99$ & $-0.25$ & $25.6$ \\
$0.8$          & $71.58$ & $-2.73$ & $22.6$ & $86.98$ & $-0.27$ & $23.9$ \\
\bottomrule
\end{tabular}
\end{center}
\end{table}

\paragraph{The compression dial.}
Retention falls strictly monotonically with $\gamma$ on both models
(Table~\ref{tab:gamma_sweep}), so $\gamma$ behaves as a dial along an accuracy--retention
trade-off rather than as a parameter with an optimum waiting to be found. We pick a value by an
explicit rule: the smallest one whose retention at $\rho_{\max}=0.5$ comes to roughly a quarter of
the context on both models. What that costs differs by model. Across the full sweep Llama-3.1-8B
gives up $1.09$ accuracy points for $12.3$ points of retention, whereas Qwen3-30B-A3B's accuracy
moves by only $0.15$ points, and with no monotonic trend, over a $9.7$-point swing. We have no
repeated-run uncertainty for these arms, so we report that spread rather than calling the
Qwen3-30B-A3B difference negligible.

\paragraph{Why the two paths aggregate differently.}
Path A feeds an entropy normalized by $\log(N-w_{\mathrm{tr}})$ and a mask with a threshold at uniform distribution, both of which are scale-sensitive, so it has to be a genuine mixture of the probe-query distributions. Taking a maximum and re-normalizing still gives a distribution, but not that mixture: it preserves each row's peaks and at the same time takes the maximum of $w$ noise floors, which sits roughly $\log w$ tail-widths above any single floor. The entropy rises, the threshold climbs, and no signal has been added. Path B uses a maximum for recall, keeping any key that one probe query finds decisive. The same inflation of the tail does affect Path B, because $\tau^{(\ell)}$ is applied to the cumulative mass of its scores, which is why changing its aggregation changes retention. Summing on Path B instead is dominated: across the four cells we ran --- Llama-3.1-8B and
Qwen3-30B-A3B, each at $w=32$ and $w=128$, on RULER at 128K and $\rho_{\max}=0.5$ --- it costs
$1.5$--$3.5$ points of additional retention at equal or worse accuracy.

\paragraph{What concentration is actually measuring.}
Probing the first four tokens across all layers and all thirteen tasks separates the two paths
cleanly, and they behave completely differently. On the budget path those four tokens carry
$48.5$--$68.7\%$ of the mass on Llama-3.1-8B and $59.4$--$59.8\%$ on Qwen3-30B-A3B; on the ranking
path they carry about $1\%$. Excluding them from the budget path collapses $C^{(\ell)}$ from
$0.63$--$0.73$ to $0.23$--$0.36$ and raises retention by $55\%$ in this cell, from $22.5\%$ to $34.9\%$ in a 15-sample-per-task probe of the shipped arm on Llama-3.1-8B at
128K (Table~\ref{tab:gamma_sweep} reports $24.9\%$ for the same arm over the full evaluation). Concentration is therefore, to a large extent, a sink-mass
detector. What the intervention establishes is that this sink mass is load-bearing for the
current rule, since it is precisely what drives the threshold down; it also means that $C^{(\ell)}$
should not be read as a measure of semantic peakedness. The ranking path needs no such care: value scaling already keeps sinks out
of it \citep{valuematters}, because they carry small value norms, and excluding them explicitly
is worth $+0.07$ points with nine of thirteen tasks unchanged, so we ship with sink exclusion
off.

\paragraph{Selection granularity.}
Section~\ref{sec:gqa_serving} motivates the shared index set on storage grounds; we also ran a
per-head variant, and two effects work against it. A rectangular cache admits one retained count
per layer, so a per-head rule must store $\max_h k_h$ entries for every head and the most
demanding head sets the footprint for all. And each head's score distribution is more peaked than
the head-summed one, so the per-head thresholds come out individually lower: the variant spends
less cache rather than more, and pays in accuracy instead. At $w=128$ and $\rho_{\max}=0.5$ on
Llama-3.1-8B it retains $19.5\%$ against the shared rule's nearest matched point at $22.3\%$, and
loses $8.8$ points on \texttt{niah\_single\_3}. Retaining more attention mass per head while scoring worse is evidence that
retained mass and answer accuracy come apart --- the mean across KV heads in the shared rule acts
as a consensus vote that independent per-head budgets do not reproduce.

\subsection{Why Both Signals, and What That Explains}
\label{sec:a_signals}
\label{app:sc_corr}

\paragraph{Which signal predicts retention.}
Table~\ref{tab:sc_corr} asks a simple question: across the 13 RULER tasks, does a task's realized
retention track $S$, $C$, or their product? Both signals are averaged over the layers the method
adapts, that is $[\ell_{\text{skip}}, L)$, and the product is the mean of the per-layer products
$\operatorname{mean}_\ell(S^{(\ell)}C^{(\ell)})$ rather than the product of the two means. Every
correlation comes out negative, and since they are taken across tasks they say something about
tasks and not about layers: the tasks whose adapted layers are more stable and more peaked on
average are the ones ATP compresses hardest. What changes from cell to cell is which signal
carries that relation. Concentration never leads, and at 128K leaving out any single task can
flip its sign, so it cannot be used on its own. Stability and the product take turns, five cells
each, and they swap places between the two models at the longest length. That neither one is
reliable everywhere is why the rule uses both. None of this says which layers get compressed, and
the correlation is partly circular to begin with, since the controller already sets retention
from $S^{(\ell)}C^{(\ell)}$; the ablation in Section~\ref{sec:a_ablations} is the direct test,
and what it shows is that stability keeps the rule from over-compressing at the shared $\gamma$,
not that it picks better tokens at matched memory.

\begin{table}[h]
\caption{Spearman correlation between per-task realized retention and each signal, at
$\rho_{\max}=0.5$, over 13 RULER tasks. \textbf{Bold}: the leading signal in each cell. $C$ never
leads; at 128K its leave-one-out range straddles zero on both models, and the two-sided Spearman
$p$-values are $0.71$ and $0.68$.}
\label{tab:sc_corr}
\begin{center}
\small
\begin{tabular}{llccc}
\toprule
\textbf{Model} & \textbf{ISL} & $S$ & $C$ & $\text{mean}(S\cdot C)$ \\
\midrule
Llama-3.1-8B  & 32K  & $-0.90$ & $-0.55$ & $\mathbf{-0.91}$ \\
              & 64K  & $\mathbf{-0.91}$ & $-0.48$ & $-0.81$ \\
              & 128K & $\mathbf{-0.71}$ & $-0.12$ & $-0.37$ \\
\midrule
Qwen3-30B-A3B & 32K  & $-0.81$ & $-0.42$ & $\mathbf{-0.82}$ \\
              & 64K  & $-0.63$ & $-0.41$ & $\mathbf{-0.82}$ \\
              & 128K & $-0.49$ & $-0.13$ & $\mathbf{-0.64}$ \\
\midrule
Mistral-7B    & 16K  & $\mathbf{-0.99}$ & $-0.33$ & $-0.94$ \\
              & 32K  & $\mathbf{-0.96}$ & $-0.34$ & $-0.77$ \\
\midrule
Qwen3-8B      & 16K  & $\mathbf{-0.89}$ & $-0.50$ & $-0.84$ \\
              & 32K  & $-0.82$ & $-0.40$ & $\mathbf{-0.83}$ \\
\bottomrule
\end{tabular}
\end{center}
\end{table}

\paragraph{What varies, and along which axis.}
Both signals move along two axes. A fixed schedule can approximate one model's depth profile,
but it cannot adapt that profile's shape across models or its level across prompts. Depth is
the larger of the two: a decomposition over (layer $\times$ task) puts between $50\%$ and $95\%$
of the variation on depth and at most $22\%$ on the task. That would be good news for a depth
schedule if every model had the same profile, but they do not. Compare the per-model
concentration profiles and Llama-3.1-8B and Qwen3-30B-A3B come out \emph{anti-correlated}, while
Llama-3.1-8B agrees with Mistral-7B and the two Qwen models agree with each other. Four models
are too few to say whether that follows the model family or the architecture; they are enough to
say that no single depth shape fits all four. The task is the second axis, and what it moves is
the level stability settles at rather than the shape of the curve. That level is what produces
the per-task retention of Section~\ref{sec:a_adaptive}.

A fixed schedule has to commit to one shape and one level whatever the model and whatever the
task, and it is suggestive that among attention-score methods the layer-budget family is where
the largest accuracy losses sit: at $\rho_{\max}=0.5$, taking each model at its longest evaluated
length, PyramidKV loses $1.86$ points on Llama-3.1-8B, $5.12$ on Mistral-7B, $7.90$ on
Qwen3-30B-A3B and $8.27$ on Qwen3-8B. We report the association without claiming the profiles
cause it. It is not a mixture-of-experts effect, at least: Qwen3-8B is dense and loses the most
of the four.

\subsection{Additional Analysis}
\label{app:extra_analysis}

\paragraph{Iso-retention.}
The main comparison is at equal capacity. To compare at equal \emph{retention} as well,
Table~\ref{tab:iso_retention} sets ATP beside Ada-SnapKV at the capacities that land nearest its
realized retention on Qwen3-30B-A3B. ATP's relative standing improves monotonically as
provisioning tightens: at the loosest cap it is behind and holds slightly more cache, in the
middle the two are level, and at the tightest it is ahead on both axes at once, holding less
cache and losing less accuracy. The capacity sweep shows the same ordering. On Llama-3.1-8B, ATP's retention
sits between two measured Ada-SnapKV capacities and it is behind by $0.70$--$0.93$ points either
way. We claim no general iso-retention win.

\begin{table}[h]
\caption{Iso-retention on Qwen3-30B-A3B, RULER at 128K. $\Delta$ is accuracy against the full
cache; \emph{ret.} is realized KV retention (\%), which for a fixed method is its capacity. The
$\rho_{\max}=0.20$ anchor was run specifically to place a measured point beside ATP at
$\rho_{\max}=0.25$.}
\label{tab:iso_retention}
\begin{center}
\small
\begin{tabular}{lrrr}
\toprule
\textbf{Method} & \textbf{Capacity} & \textbf{ret.} & $\Delta$ \\
\midrule
Ada-SnapKV & $0.25$ & $25.0$ & $-0.08$ \\
ATP        & $0.5$  & $25.6$ & $-0.25$ \\
\midrule
Ada-SnapKV & $0.20$ & $20.0$ & $-0.35$ \\
ATP        & $0.25$ & $18.7$ & $-0.39$ \\
\midrule
Ada-SnapKV & $0.10$ & $10.0$ & $-2.71$ \\
ATP        & $0.1$  & $9.0$  & $-1.59$ \\
\bottomrule
\end{tabular}
\end{center}
\end{table}

This also bounds what the evaluated fixed methods do when provisioned aggressively: at $\rho_{\max}=0.1$
the most accurate fixed baseline measures $9.76\times$ at $-3.90$ on Llama-3.1-8B
(Ada-PyramidKV) and $10.03\times$ at $-2.71$ on Qwen3-30B-A3B (Ada-SnapKV); the largest
reductions at that cap are $9.92\times$ and $10.13\times$, at lower accuracy. Fixed methods are not confined to small reductions, and the
iso-cap claim of Section~\ref{sec:r_frontier} is about equal provisioning rather than a ceiling.

\paragraph{Why the margin narrows at a lower capacity.}
The margin over the fixed method with the largest reduction falls from $1.94$--$2.21\times$ at $\rho_{\max}=0.5$
to $1.31$--$1.32\times$ at $0.25$ and $1.03$--$1.05\times$ at $0.1$. The reason is visible in
Figure~\ref{fig:retention_per_layer}: at $\rho_{\max}=0.5$ the ceiling binds on only a handful of
early layers, so halving the capacity clips those and leaves the rest untouched, and ATP's realized
retention falls by only a fifth to a quarter --- $24.9\%$ to $20.4\%$ on Llama-3.1-8B and $25.6\%$
to $18.7\%$ on Qwen3-30B-A3B --- where a fixed method's halves by construction. The two converge
because the baseline has further to fall, not because ATP stops adapting. $\rho_{\max}=0.25$ is
therefore a usable operating point rather than a regime the method breaks in: ATP still reaches
$5.24\times$ against a fixed $4.00\times$ on Qwen3-30B-A3B, bounded there by the retention floor
rather than by the ceiling.

\paragraph{Worst-task exclusion, and reading results per length.}
On Llama-3.1-8B at 128K and $\rho_{\max}=0.5$, excluding \texttt{niah\_multikey\_3} moves the
benchmark loss from $-2.45$ to $-0.72$ points, and the mean KV-memory reduction from
$4.42\times$ to $4.46\times$ --- it does not fall, because the excluded task is the cache-hungry
one. Retaining more recovers little: at $\gamma=0.5$, which retains $30.9\%$ rather than $24.9\%$,
that task is still $17.2$ points down, which points to a ranking failure rather than a budget one.
The same exercise transfers to Qwen3-30B-A3B, but the excluded task is
an aggregation task rather than a multi-key retrieval one and it changes with length
(\texttt{cwe} at 32K and 64K, \texttt{fwe} at 128K); excluding the worst task at each length
brings the loss from $-1.99$, $-1.09$ and $-0.25$ to $-0.68$, $-0.30$ and $+0.04$. Because the
benchmark loss is already inside one point at 128K the move adds little there, so we report it as
a weaker instance of the same effect. Those same per-length figures show why results must be read
per sequence length rather than averaged: at $\rho_{\max}=0.5$ the cost on Qwen3-30B-A3B falls as
the context grows while on Llama-3.1-8B it rises ($-0.75$, $-2.26$, $-2.45$). Shorter lengths are
evaluated and appear in the per-model tables and the signal correlations, but they are not part of
the main comparison and we make no claim about ATP below 32K.

\subsection{Detailed Results}
\label{app:full_results}

Methods are grouped by the nominal budget $\rho_{\max}$ they are configured with, not by the
retention they realize, so each block is an iso-cap comparison; accuracy is reported per sequence
length and never averaged across lengths. Three baselines do not hold to the nominal per-layer
ceiling: PyramidKV, Ada-PyramidKV and DynamicKV conserve the total budget while exceeding the
ceiling in individual layers.

\subsubsection{RULER}
\label{app:ruler}

Tables~\ref{tab:ruler_llama}--\ref{tab:ruler_qwen3_8b} report RULER accuracy for each model at
every capacity, broken down over the thirteen tasks at every evaluated context length. They are the source for the figures quoted in Section~\ref{sec:r_accuracy}, and the only place
the detailed RULER accuracy of Mistral-7B and Qwen3-8B is reported; those two stop at 32K, the
limit of their context windows.

\makeatletter
\let\ATPsavedtable\table
\renewcommand{\table}[1][]{\@float{table}[!tp]}
\makeatother

\input{tables/ruler_per_model_llama.tex}
\input{tables/ruler_per_model_qwen3_30b.tex}

\clearpage
\input{tables/ruler_per_model_mistral.tex}
\input{tables/ruler_per_model_qwen3_8b.tex}

\subsubsection{LongBench}
\label{app:longbench}

Tables~\ref{tab:lb_llama}--\ref{tab:lb_qwen3_8b} report LongBench scores per dataset for each
model and capacity, grouped by the benchmark's six categories, with the benchmark average in the
final column. They are the source for Table~\ref{tab:lb_main} and for the within-one-point claim
of Section~\ref{sec:r_longbench} on the three models it does not show. Every average is over all
16 datasets.

\input{tables/lb_per_model_llama.tex}
\input{tables/lb_per_model_qwen3_30b.tex}
\input{tables/lb_per_model_mistral.tex}
\input{tables/lb_per_model_qwen3_8b.tex}

\makeatletter
\let\table\ATPsavedtable
\makeatother

\end{document}

%% file: math_commands.tex
\usepackage{amsmath,amsfonts,bm}

\def\eqref#1{equation~\ref{#1}}
\def\Eqref#1{Equation~\ref{#1}}

\def\1{\bm{1}}

\def\va{{\bm{a}}}

\def\vm{{\bm{m}}}

\def\mK{{\bm{K}}}

\def\mV{{\bm{V}}}

\DeclareMathAlphabet{\mathsfit}{\encodingdefault}{\sfdefault}{m}{sl}
\SetMathAlphabet{\mathsfit}{bold}{\encodingdefault}{\sfdefault}{bx}{n}

\newcommand{\R}{\mathbb{R}}



%% file: tables/ruler_overall_qwen3_30b_cap0_1.tex
\setlength{\tabcolsep}{3.4pt}
\begin{tabular}{lrrrr}
\toprule
 & \multicolumn{4}{c}{$\rho_{\max}{=}0.1$} \\
\cmidrule(lr){2-5}
Method & 32K & 64K & 128K & Avg. \\
\midrule
Full Cache & 93.51 & 92.35 & 87.25 & 91.04 \\
\midrule
Ada-SnapKV & 87.15 & 88.15 & 84.54 & 86.61 \\
Ada-PyramidKV & 68.20 & 72.98 & 70.82 & 70.67 \\
SnapKV & 86.72 & 88.14 & 83.62 & 86.16 \\
PyramidKV & 73.18 & 75.11 & 72.09 & 73.46 \\
DynamicKV & 81.30 & 81.73 & 77.87 & 80.30 \\
KeyDiff & 52.83 & 56.85 & 46.26 & 51.98 \\
\textbf{ATP (ours)} & \textbf{89.66} & \textbf{89.85} & \textbf{85.65} & \textbf{88.39} \\
\bottomrule
\end{tabular}

%% file: tables/ruler_per_model_llama.tex
\begin{table}[t]
\caption{RULER accuracy (\%) per task for Llama-3.1-8B-Instruct. Ret.: ATP's realized KV retention (\%) in that block.}
\label{tab:ruler_llama}
\centering
\scriptsize
\setlength{\tabcolsep}{2pt}
\resizebox{\ifdim\width>\textwidth \textwidth \else \width \fi}{!}{%
\begin{tabular}{lrrrrrrrrrrrrrrr}
\toprule
Method & S-NIAH-1 & S-NIAH-2 & S-NIAH-3 & MK-NIAH-1 & MK-NIAH-2 & MK-NIAH-3 & MQ-NIAH & MV-NIAH & CWE & FWE & VT & QA-1 & QA-2 & Avg. & Ret. \\
\midrule
\multicolumn{16}{c}{\textit{Llama-3.1-8B-Instruct, $\rho_{\max}=0.1$, context length = 32K}} \\
\midrule
Full Cache & 100.0 & 100.0 & 100.0 & 99.4 & 99.8 & 99.0 & 99.0 & 99.1 & 0.7 & 85.7 & 97.0 & 77.8 & 49.4 & 85.1 &  \\
Ada-SnapKV & 100.0 & 99.8 & 99.0 & 99.4 & 99.4 & 57.6 & 99.3 & 98.9 & 10.7 & 69.9 & 94.4 & 77.8 & 49.4 & 81.2 &  \\
Ada-PyramidKV & 100.0 & 99.8 & 97.6 & 99.2 & 99.2 & 57.8 & 99.3 & 99.2 & 7.7 & 68.8 & 95.5 & 77.8 & 49.6 & 80.9 &  \\
SnapKV & 100.0 & 99.2 & 99.4 & 99.2 & 99.4 & 42.2 & 99.3 & 99.2 & 12.4 & 72.9 & 92.6 & 77.6 & 49.6 & 80.2 &  \\
PyramidKV & 100.0 & 100.0 & 88.6 & 99.2 & 99.0 & 2.2 & 99.5 & 99.3 & 3.6 & 72.1 & 94.6 & 77.2 & 50.2 & 75.8 &  \\
DynamicKV & 100.0 & 99.6 & 96.4 & 99.2 & 99.4 & 6.8 & 99.0 & 99.2 & 9.2 & 71.8 & 94.0 & 77.2 & 49.2 & 77.0 &  \\
KeyDiff & 100.0 & 100.0 & 99.0 & 98.8 & 10.4 & 0.0 & 99.2 & 98.7 & 1.5 & 62.5 & 92.4 & 56.2 & 41.0 & 66.1 &  \\
ATP & 100.0 & 99.0 & 99.6 & 98.6 & 99.2 & 51.8 & 99.3 & 98.8 & 13.5 & 74.3 & 89.0 & 77.2 & 49.6 & 80.8 & 9.1 \\
\midrule
\multicolumn{16}{c}{\textit{Llama-3.1-8B-Instruct, $\rho_{\max}=0.1$, context length = 64K}} \\
\midrule
Full Cache & 100.0 & 100.0 & 99.8 & 99.4 & 94.6 & 98.4 & 98.8 & 96.2 & 0.1 & 87.2 & 91.4 & 77.4 & 47.0 & 83.9 &  \\
Ada-SnapKV & 100.0 & 98.8 & 99.6 & 99.4 & 92.6 & 61.6 & 99.5 & 96.7 & 0.2 & 70.9 & 89.6 & 75.2 & 47.0 & 79.3 &  \\
Ada-PyramidKV & 100.0 & 99.6 & 99.0 & 99.2 & 93.4 & 68.2 & 99.2 & 97.2 & 0.9 & 74.8 & 89.6 & 76.2 & 48.2 & 80.4 &  \\
SnapKV & 100.0 & 97.2 & 99.0 & 99.2 & 92.8 & 37.8 & 99.3 & 96.1 & 0.3 & 73.8 & 86.9 & 75.0 & 47.0 & 77.3 &  \\
PyramidKV & 100.0 & 99.2 & 97.8 & 99.0 & 94.0 & 11.8 & 99.1 & 97.3 & 0.6 & 76.1 & 88.8 & 76.2 & 47.6 & 76.0 &  \\
DynamicKV & 100.0 & 98.0 & 99.4 & 99.4 & 93.8 & 14.6 & 99.7 & 96.1 & 0.3 & 73.0 & 88.6 & 75.4 & 46.8 & 75.8 &  \\
KeyDiff & 100.0 & 99.8 & 98.8 & 96.0 & 8.0 & 0.0 & 96.9 & 95.0 & 0.1 & 67.2 & 84.5 & 54.8 & 40.4 & 64.7 &  \\
ATP & 100.0 & 96.2 & 100.0 & 98.8 & 92.8 & 44.4 & 99.3 & 96.3 & 0.3 & 79.6 & 82.9 & 75.6 & 47.2 & 78.0 & 9.3 \\
\midrule
\multicolumn{16}{c}{\textit{Llama-3.1-8B-Instruct, $\rho_{\max}=0.1$, context length = 128K}} \\
\midrule
Full Cache & 100.0 & 98.4 & 99.8 & 96.0 & 75.8 & 59.6 & 97.5 & 92.7 & 0.0 & 74.1 & 56.5 & 71.6 & 44.0 & 74.3 &  \\
Ada-SnapKV & 100.0 & 99.0 & 98.0 & 96.2 & 69.8 & 27.2 & 97.7 & 91.8 & 0.0 & 56.5 & 56.0 & 71.2 & 43.8 & 69.8 &  \\
Ada-PyramidKV & 100.0 & 99.2 & 97.8 & 96.6 & 69.2 & 33.6 & 97.5 & 93.2 & 0.0 & 56.1 & 55.3 & 72.2 & 44.4 & 70.4 &  \\
SnapKV & 100.0 & 98.6 & 97.2 & 96.0 & 69.4 & 14.6 & 98.0 & 92.2 & 0.1 & 54.8 & 56.4 & 71.4 & 43.8 & 68.7 &  \\
PyramidKV & 100.0 & 99.0 & 92.2 & 96.8 & 71.0 & 5.8 & 97.3 & 92.4 & 0.1 & 53.3 & 56.0 & 71.8 & 43.4 & 67.6 &  \\
DynamicKV & 100.0 & 98.6 & 92.2 & 96.2 & 71.2 & 5.0 & 96.3 & 90.8 & 0.1 & 53.9 & 56.2 & 70.6 & 43.2 & 67.3 &  \\
KeyDiff & 100.0 & 99.0 & 72.2 & 87.2 & 4.4 & 0.0 & 91.4 & 88.6 & 0.1 & 45.9 & 57.7 & 51.2 & 35.8 & 56.4 &  \\
ATP & 100.0 & 97.8 & 99.0 & 96.4 & 73.0 & 14.8 & 97.5 & 92.0 & 0.1 & 59.5 & 59.0 & 71.6 & 44.4 & 69.6 & 9.7 \\
\midrule
\multicolumn{16}{c}{\textit{Llama-3.1-8B-Instruct, $\rho_{\max}=0.25$, context length = 32K}} \\
\midrule
Full Cache & 100.0 & 100.0 & 100.0 & 99.4 & 99.8 & 99.0 & 99.0 & 99.1 & 0.7 & 85.7 & 97.0 & 77.8 & 49.4 & 85.1 &  \\
Ada-SnapKV & 100.0 & 99.8 & 99.8 & 99.4 & 99.4 & 96.0 & 99.2 & 99.2 & 6.1 & 76.3 & 96.4 & 77.8 & 49.4 & 84.5 &  \\
Ada-PyramidKV & 100.0 & 100.0 & 99.8 & 99.4 & 99.4 & 96.4 & 99.0 & 99.3 & 8.5 & 75.3 & 96.5 & 77.4 & 50.0 & 84.7 &  \\
SnapKV & 100.0 & 99.8 & 99.8 & 99.4 & 99.2 & 84.8 & 99.5 & 99.0 & 6.7 & 76.1 & 95.4 & 77.6 & 49.4 & 83.6 &  \\
PyramidKV & 100.0 & 100.0 & 99.4 & 99.4 & 99.4 & 29.8 & 99.2 & 99.2 & 6.5 & 74.7 & 96.1 & 77.6 & 50.2 & 79.3 &  \\
DynamicKV & 100.0 & 99.8 & 99.8 & 99.4 & 99.4 & 38.8 & 99.2 & 99.0 & 8.8 & 75.6 & 96.3 & 77.6 & 49.6 & 80.3 &  \\
KeyDiff & 100.0 & 100.0 & 100.0 & 99.4 & 40.0 & 2.2 & 99.2 & 99.6 & 2.5 & 71.3 & 95.3 & 65.0 & 45.6 & 70.8 &  \\
ATP & 100.0 & 100.0 & 99.8 & 99.2 & 99.4 & 82.0 & 99.2 & 99.3 & 13.3 & 76.8 & 92.2 & 77.8 & 49.6 & 83.7 & 18.7 \\
\midrule
\multicolumn{16}{c}{\textit{Llama-3.1-8B-Instruct, $\rho_{\max}=0.25$, context length = 64K}} \\
\midrule
Full Cache & 100.0 & 100.0 & 99.8 & 99.4 & 94.6 & 98.4 & 98.8 & 96.2 & 0.1 & 87.2 & 91.4 & 77.4 & 47.0 & 83.9 &  \\
Ada-SnapKV & 100.0 & 99.8 & 100.0 & 99.4 & 94.0 & 92.0 & 99.0 & 97.1 & 0.1 & 79.3 & 90.1 & 76.6 & 47.4 & 82.7 &  \\
Ada-PyramidKV & 100.0 & 100.0 & 100.0 & 99.4 & 94.4 & 95.6 & 98.9 & 97.0 & 0.7 & 78.5 & 90.2 & 77.4 & 47.8 & 83.1 &  \\
SnapKV & 100.0 & 99.0 & 100.0 & 99.2 & 93.4 & 71.8 & 99.2 & 96.8 & 0.1 & 77.3 & 89.8 & 75.6 & 47.0 & 80.7 &  \\
PyramidKV & 100.0 & 100.0 & 100.0 & 99.2 & 94.4 & 50.8 & 99.2 & 97.8 & 0.7 & 75.4 & 90.3 & 76.8 & 47.2 & 79.4 &  \\
DynamicKV & 100.0 & 99.4 & 100.0 & 99.2 & 94.4 & 46.8 & 99.2 & 96.7 & 0.2 & 77.9 & 90.4 & 76.4 & 46.8 & 79.0 &  \\
KeyDiff & 100.0 & 100.0 & 100.0 & 99.2 & 30.0 & 0.6 & 98.7 & 98.0 & 0.1 & 76.7 & 88.2 & 62.2 & 42.2 & 68.9 &  \\
ATP & 100.0 & 99.2 & 100.0 & 99.2 & 93.4 & 71.6 & 99.2 & 97.6 & 0.1 & 78.5 & 87.4 & 75.8 & 47.6 & 80.7 & 19.0 \\
\midrule
\multicolumn{16}{c}{\textit{Llama-3.1-8B-Instruct, $\rho_{\max}=0.25$, context length = 128K}} \\
\midrule
Full Cache & 100.0 & 98.4 & 99.8 & 96.0 & 75.8 & 59.6 & 97.5 & 92.7 & 0.0 & 74.1 & 56.5 & 71.6 & 44.0 & 74.3 &  \\
Ada-SnapKV & 100.0 & 98.2 & 99.6 & 96.0 & 72.0 & 49.0 & 97.5 & 93.3 & 0.0 & 67.9 & 56.5 & 71.8 & 43.8 & 72.7 &  \\
Ada-PyramidKV & 100.0 & 99.0 & 99.8 & 96.0 & 71.6 & 54.2 & 97.5 & 93.5 & 0.0 & 62.4 & 56.2 & 72.0 & 44.2 & 72.8 &  \\
SnapKV & 100.0 & 98.4 & 99.6 & 96.2 & 72.0 & 31.2 & 97.8 & 92.8 & 0.0 & 65.4 & 56.0 & 71.8 & 44.2 & 71.2 &  \\
PyramidKV & 100.0 & 99.2 & 99.2 & 96.4 & 72.6 & 24.6 & 98.0 & 93.3 & 0.0 & 56.3 & 55.9 & 71.4 & 43.8 & 70.1 &  \\
DynamicKV & 100.0 & 98.6 & 99.0 & 96.4 & 73.2 & 18.4 & 97.2 & 92.3 & 0.0 & 64.8 & 58.2 & 71.6 & 43.0 & 70.2 &  \\
KeyDiff & 100.0 & 99.0 & 97.0 & 96.4 & 13.6 & 0.8 & 97.5 & 93.7 & 0.0 & 64.2 & 56.1 & 59.6 & 38.6 & 62.8 &  \\
ATP & 100.0 & 98.2 & 99.6 & 96.2 & 74.0 & 27.8 & 97.9 & 92.2 & 0.0 & 64.6 & 58.7 & 71.4 & 44.2 & 71.1 & 20.4 \\
\midrule
\multicolumn{16}{c}{\textit{Llama-3.1-8B-Instruct, $\rho_{\max}=0.5$, context length = 32K}} \\
\midrule
Full Cache & 100.0 & 100.0 & 100.0 & 99.4 & 99.8 & 99.0 & 99.0 & 99.1 & 0.7 & 85.7 & 97.0 & 77.8 & 49.4 & 85.1 &  \\
Ada-SnapKV & 100.0 & 100.0 & 100.0 & 99.4 & 99.4 & 99.2 & 99.0 & 99.2 & 1.5 & 82.9 & 96.6 & 77.6 & 49.2 & 84.9 &  \\
Ada-PyramidKV & 100.0 & 100.0 & 100.0 & 99.4 & 99.6 & 99.0 & 99.0 & 99.1 & 4.9 & 81.7 & 96.6 & 78.0 & 49.4 & 85.1 &  \\
SnapKV & 100.0 & 100.0 & 99.8 & 99.4 & 99.4 & 97.6 & 99.3 & 98.9 & 1.8 & 83.2 & 96.8 & 77.8 & 49.6 & 84.9 &  \\
PyramidKV & 100.0 & 100.0 & 100.0 & 99.4 & 99.8 & 90.2 & 99.0 & 99.2 & 4.3 & 78.9 & 96.6 & 78.0 & 49.6 & 84.2 &  \\
DynamicKV & 100.0 & 100.0 & 99.8 & 99.4 & 99.4 & 94.2 & 99.1 & 99.0 & 3.2 & 82.1 & 96.7 & 77.8 & 49.4 & 84.6 &  \\
KeyDiff & 100.0 & 100.0 & 100.0 & 99.4 & 71.4 & 16.0 & 99.2 & 99.6 & 1.4 & 79.9 & 96.3 & 72.6 & 48.0 & 75.7 &  \\
ATP & 100.0 & 100.0 & 100.0 & 99.2 & 99.8 & 90.2 & 99.2 & 99.7 & 12.0 & 77.3 & 93.0 & 77.2 & 49.6 & 84.4 & 24.6 \\
\midrule
\multicolumn{16}{c}{\textit{Llama-3.1-8B-Instruct, $\rho_{\max}=0.5$, context length = 64K}} \\
\midrule
Full Cache & 100.0 & 100.0 & 99.8 & 99.4 & 94.6 & 98.4 & 98.8 & 96.2 & 0.1 & 87.2 & 91.4 & 77.4 & 47.0 & 83.9 &  \\
Ada-SnapKV & 100.0 & 100.0 & 100.0 & 99.4 & 94.8 & 97.6 & 98.8 & 96.5 & 0.1 & 84.9 & 91.0 & 77.2 & 47.2 & 83.7 &  \\
Ada-PyramidKV & 100.0 & 100.0 & 100.0 & 99.4 & 94.8 & 98.8 & 98.8 & 96.3 & 0.2 & 82.8 & 90.9 & 77.4 & 47.8 & 83.6 &  \\
SnapKV & 100.0 & 99.8 & 100.0 & 99.4 & 94.2 & 92.8 & 99.0 & 97.0 & 0.1 & 83.4 & 91.0 & 76.8 & 47.6 & 83.2 &  \\
PyramidKV & 100.0 & 100.0 & 100.0 & 99.4 & 94.8 & 89.0 & 98.8 & 96.9 & 0.6 & 77.9 & 90.8 & 77.4 & 47.8 & 82.6 &  \\
DynamicKV & 100.0 & 100.0 & 100.0 & 99.2 & 94.6 & 87.6 & 98.9 & 97.0 & 0.1 & 83.1 & 90.9 & 77.0 & 46.6 & 82.7 &  \\
KeyDiff & 100.0 & 100.0 & 100.0 & 99.4 & 57.8 & 12.4 & 99.0 & 97.0 & 0.1 & 83.3 & 90.2 & 69.2 & 44.6 & 73.3 &  \\
ATP & 100.0 & 99.8 & 100.0 & 99.2 & 94.0 & 80.2 & 99.0 & 97.8 & 0.1 & 79.1 & 88.0 & 76.2 & 47.4 & 81.6 & 23.7 \\
\midrule
\multicolumn{16}{c}{\textit{Llama-3.1-8B-Instruct, $\rho_{\max}=0.5$, context length = 128K}} \\
\midrule
Full Cache & 100.0 & 98.4 & 99.8 & 96.0 & 75.8 & 59.6 & 97.5 & 92.7 & 0.0 & 74.1 & 56.5 & 71.6 & 44.0 & 74.3 &  \\
Ada-SnapKV & 100.0 & 98.4 & 99.8 & 96.2 & 74.4 & 58.2 & 97.8 & 92.7 & 0.0 & 72.5 & 57.1 & 71.8 & 43.8 & 74.0 &  \\
Ada-PyramidKV & 100.0 & 98.6 & 99.8 & 96.0 & 74.4 & 58.2 & 97.3 & 92.3 & 0.0 & 67.1 & 56.2 & 71.8 & 44.2 & 73.5 &  \\
SnapKV & 100.0 & 98.2 & 99.8 & 96.2 & 73.8 & 50.0 & 97.7 & 92.8 & 0.0 & 71.7 & 56.5 & 71.8 & 43.8 & 73.2 &  \\
PyramidKV & 100.0 & 98.6 & 99.8 & 96.0 & 74.2 & 48.4 & 97.6 & 93.2 & 0.0 & 62.2 & 56.0 & 71.8 & 44.0 & 72.4 &  \\
DynamicKV & 100.0 & 98.2 & 99.8 & 96.2 & 74.6 & 42.0 & 97.8 & 93.2 & 0.0 & 72.0 & 57.0 & 71.6 & 44.0 & 72.8 &  \\
KeyDiff & 100.0 & 98.8 & 99.8 & 96.2 & 36.2 & 7.6 & 97.7 & 93.0 & 0.0 & 70.8 & 57.0 & 65.2 & 41.6 & 66.5 &  \\
ATP & 100.0 & 98.2 & 99.8 & 96.2 & 74.4 & 36.4 & 97.8 & 92.2 & 0.0 & 65.4 & 58.3 & 71.2 & 44.2 & 71.9 & 24.9 \\
\bottomrule
\end{tabular}
}
\end{table}

%% file: tables/ruler_per_model_qwen3_30b.tex
\begin{table}[t]
\caption{RULER accuracy (\%) per task for Qwen3-30B-A3B-Instruct-2507-FP8. Ret.: ATP's realized KV retention (\%) in that block.}
\label{tab:ruler_qwen3_30b}
\centering
\scriptsize
\setlength{\tabcolsep}{2pt}
\resizebox{\ifdim\width>\textwidth \textwidth \else \width \fi}{!}{%
\begin{tabular}{lrrrrrrrrrrrrrrr}
\toprule
Method & S-NIAH-1 & S-NIAH-2 & S-NIAH-3 & MK-NIAH-1 & MK-NIAH-2 & MK-NIAH-3 & MQ-NIAH & MV-NIAH & CWE & FWE & VT & QA-1 & QA-2 & Avg. & Ret. \\
\midrule
\multicolumn{16}{c}{\textit{Qwen3-30B-A3B-Instruct-2507-FP8, $\rho_{\max}=0.1$, context length = 32K}} \\
\midrule
Full Cache & 100.0 & 100.0 & 100.0 & 100.0 & 100.0 & 100.0 & 100.0 & 99.1 & 89.0 & 85.7 & 100.0 & 81.4 & 60.4 & 93.5 &  \\
Ada-SnapKV & 100.0 & 99.8 & 84.8 & 100.0 & 82.6 & 86.8 & 100.0 & 98.8 & 61.4 & 78.6 & 99.8 & 80.6 & 59.8 & 87.2 &  \\
Ada-PyramidKV & 100.0 & 99.8 & 8.2 & 98.6 & 36.0 & 27.0 & 99.5 & 78.0 & 25.9 & 72.0 & 100.0 & 81.4 & 60.2 & 68.2 &  \\
SnapKV & 100.0 & 99.8 & 89.8 & 100.0 & 82.4 & 71.2 & 100.0 & 98.9 & 66.4 & 77.4 & 100.0 & 81.0 & 60.4 & 86.7 &  \\
PyramidKV & 100.0 & 99.4 & 52.4 & 100.0 & 63.6 & 0.0 & 97.0 & 91.7 & 32.2 & 73.7 & 100.0 & 81.0 & 60.4 & 73.2 &  \\
DynamicKV & 100.0 & 99.6 & 89.6 & 100.0 & 92.6 & 0.2 & 99.5 & 97.7 & 58.9 & 77.7 & 100.0 & 81.0 & 60.2 & 81.3 &  \\
KeyDiff & 100.0 & 67.2 & 92.0 & 69.4 & 1.8 & 0.0 & 56.0 & 54.0 & 18.8 & 67.6 & 100.0 & 34.8 & 25.2 & 52.8 &  \\
ATP & 100.0 & 99.8 & 100.0 & 100.0 & 97.2 & 95.8 & 100.0 & 99.0 & 56.4 & 76.8 & 100.0 & 80.6 & 60.0 & 89.7 & 8.6 \\
\midrule
\multicolumn{16}{c}{\textit{Qwen3-30B-A3B-Instruct-2507-FP8, $\rho_{\max}=0.1$, context length = 64K}} \\
\midrule
Full Cache & 100.0 & 100.0 & 100.0 & 99.8 & 100.0 & 99.8 & 100.0 & 99.4 & 70.5 & 94.2 & 100.0 & 79.4 & 57.4 & 92.3 &  \\
Ada-SnapKV & 100.0 & 100.0 & 91.4 & 99.8 & 88.6 & 88.2 & 100.0 & 99.5 & 51.1 & 91.3 & 100.0 & 79.6 & 56.6 & 88.2 &  \\
Ada-PyramidKV & 100.0 & 99.8 & 19.4 & 99.6 & 50.6 & 47.0 & 99.8 & 91.0 & 19.4 & 86.5 & 100.0 & 80.2 & 55.6 & 73.0 &  \\
SnapKV & 100.0 & 100.0 & 94.6 & 99.8 & 90.2 & 79.0 & 100.0 & 99.4 & 55.4 & 91.3 & 100.0 & 80.0 & 56.2 & 88.1 &  \\
PyramidKV & 100.0 & 99.8 & 62.4 & 99.6 & 77.2 & 0.0 & 98.6 & 95.8 & 24.4 & 85.1 & 100.0 & 78.8 & 54.8 & 75.1 &  \\
DynamicKV & 100.0 & 99.8 & 95.0 & 99.8 & 93.2 & 0.2 & 99.9 & 99.2 & 50.5 & 91.1 & 100.0 & 78.2 & 55.8 & 81.7 &  \\
KeyDiff & 100.0 & 69.8 & 93.6 & 79.8 & 2.4 & 0.0 & 69.1 & 66.0 & 24.5 & 80.7 & 100.0 & 30.2 & 23.0 & 56.9 &  \\
ATP & 100.0 & 99.4 & 100.0 & 99.6 & 99.0 & 94.6 & 100.0 & 99.5 & 47.7 & 91.0 & 100.0 & 80.6 & 56.6 & 89.8 & 8.8 \\
\midrule
\multicolumn{16}{c}{\textit{Qwen3-30B-A3B-Instruct-2507-FP8, $\rho_{\max}=0.1$, context length = 128K}} \\
\midrule
Full Cache & 100.0 & 100.0 & 100.0 & 99.0 & 99.4 & 99.6 & 99.8 & 99.1 & 29.7 & 81.2 & 100.0 & 75.4 & 51.0 & 87.2 &  \\
Ada-SnapKV & 100.0 & 99.6 & 96.0 & 99.0 & 89.6 & 83.6 & 99.8 & 98.6 & 28.4 & 78.7 & 100.0 & 75.6 & 50.2 & 84.5 &  \\
Ada-PyramidKV & 100.0 & 99.6 & 23.8 & 98.6 & 50.0 & 49.0 & 99.7 & 89.8 & 10.3 & 75.1 & 100.0 & 75.0 & 50.0 & 70.8 &  \\
SnapKV & 100.0 & 99.8 & 96.2 & 99.0 & 90.0 & 70.8 & 99.8 & 98.7 & 29.5 & 77.8 & 100.0 & 75.2 & 50.4 & 83.6 &  \\
PyramidKV & 100.0 & 99.8 & 59.6 & 99.0 & 68.6 & 0.2 & 98.5 & 95.8 & 12.8 & 77.3 & 100.0 & 75.2 & 50.4 & 72.1 &  \\
DynamicKV & 100.0 & 99.6 & 94.0 & 98.8 & 90.6 & 1.2 & 99.6 & 98.3 & 26.4 & 79.0 & 100.0 & 74.0 & 50.8 & 77.9 &  \\
KeyDiff & 100.0 & 48.2 & 61.8 & 59.4 & 1.8 & 0.0 & 48.3 & 48.7 & 11.8 & 71.1 & 100.0 & 30.8 & 19.6 & 46.3 &  \\
ATP & 100.0 & 99.6 & 100.0 & 98.8 & 97.4 & 92.8 & 99.8 & 99.3 & 23.7 & 75.8 & 100.0 & 75.4 & 50.8 & 85.7 & 9.0 \\
\midrule
\multicolumn{16}{c}{\textit{Qwen3-30B-A3B-Instruct-2507-FP8, $\rho_{\max}=0.25$, context length = 32K}} \\
\midrule
Full Cache & 100.0 & 100.0 & 100.0 & 100.0 & 100.0 & 100.0 & 100.0 & 99.1 & 89.0 & 85.7 & 100.0 & 81.4 & 60.4 & 93.5 &  \\
Ada-SnapKV & 100.0 & 100.0 & 98.8 & 100.0 & 97.2 & 99.2 & 100.0 & 99.0 & 87.1 & 83.5 & 100.0 & 80.8 & 60.0 & 92.7 &  \\
Ada-PyramidKV & 100.0 & 99.8 & 42.2 & 100.0 & 63.6 & 66.0 & 100.0 & 94.4 & 55.7 & 77.5 & 100.0 & 82.0 & 60.0 & 80.1 &  \\
SnapKV & 100.0 & 99.8 & 99.8 & 100.0 & 98.2 & 97.2 & 100.0 & 99.0 & 87.3 & 82.6 & 100.0 & 81.2 & 60.2 & 92.7 &  \\
PyramidKV & 100.0 & 99.8 & 85.8 & 100.0 & 87.6 & 0.4 & 99.7 & 97.0 & 54.8 & 76.7 & 100.0 & 81.4 & 59.6 & 80.2 &  \\
DynamicKV & 100.0 & 99.8 & 99.8 & 100.0 & 99.2 & 4.6 & 100.0 & 99.0 & 78.1 & 81.3 & 100.0 & 81.4 & 60.4 & 84.9 &  \\
KeyDiff & 100.0 & 99.0 & 100.0 & 99.8 & 16.4 & 0.6 & 99.3 & 98.0 & 67.3 & 75.1 & 100.0 & 53.4 & 42.6 & 73.2 &  \\
ATP & 100.0 & 100.0 & 100.0 & 100.0 & 100.0 & 99.2 & 100.0 & 98.8 & 70.9 & 78.9 & 100.0 & 80.6 & 60.0 & 91.4 & 18.0 \\
\midrule
\multicolumn{16}{c}{\textit{Qwen3-30B-A3B-Instruct-2507-FP8, $\rho_{\max}=0.25$, context length = 64K}} \\
\midrule
Full Cache & 100.0 & 100.0 & 100.0 & 99.8 & 100.0 & 99.8 & 100.0 & 99.4 & 70.5 & 94.2 & 100.0 & 79.4 & 57.4 & 92.3 &  \\
Ada-SnapKV & 100.0 & 99.2 & 99.8 & 99.6 & 98.6 & 99.4 & 100.0 & 99.6 & 70.9 & 93.2 & 100.0 & 79.6 & 57.0 & 92.1 &  \\
Ada-PyramidKV & 100.0 & 100.0 & 65.6 & 99.8 & 78.0 & 84.2 & 100.0 & 97.8 & 44.7 & 91.3 & 100.0 & 79.2 & 56.2 & 84.4 &  \\
SnapKV & 100.0 & 99.6 & 100.0 & 99.8 & 98.6 & 97.0 & 100.0 & 99.6 & 71.1 & 93.5 & 100.0 & 78.8 & 56.8 & 91.9 &  \\
PyramidKV & 100.0 & 100.0 & 89.0 & 99.8 & 93.2 & 0.4 & 100.0 & 98.2 & 44.0 & 90.5 & 100.0 & 79.0 & 56.0 & 80.8 &  \\
DynamicKV & 100.0 & 99.8 & 100.0 & 99.8 & 98.8 & 20.6 & 100.0 & 99.3 & 66.5 & 93.1 & 100.0 & 79.0 & 57.0 & 85.7 &  \\
KeyDiff & 100.0 & 99.4 & 99.8 & 99.8 & 14.8 & 0.8 & 99.9 & 97.7 & 56.2 & 86.7 & 100.0 & 48.0 & 36.6 & 72.3 &  \\
ATP & 100.0 & 99.8 & 100.0 & 99.8 & 99.8 & 98.4 & 100.0 & 99.3 & 60.3 & 92.2 & 100.0 & 79.4 & 56.4 & 91.2 & 18.7 \\
\midrule
\multicolumn{16}{c}{\textit{Qwen3-30B-A3B-Instruct-2507-FP8, $\rho_{\max}=0.25$, context length = 128K}} \\
\midrule
Full Cache & 100.0 & 100.0 & 100.0 & 99.0 & 99.4 & 99.6 & 99.8 & 99.1 & 29.7 & 81.2 & 100.0 & 75.4 & 51.0 & 87.2 &  \\
Ada-SnapKV & 100.0 & 99.4 & 100.0 & 99.0 & 96.6 & 97.2 & 99.8 & 99.0 & 34.4 & 80.9 & 100.0 & 76.0 & 51.0 & 87.2 &  \\
Ada-PyramidKV & 100.0 & 99.2 & 69.0 & 98.8 & 76.6 & 83.6 & 99.8 & 97.0 & 19.2 & 77.5 & 100.0 & 75.6 & 50.6 & 80.5 &  \\
SnapKV & 100.0 & 99.2 & 100.0 & 99.0 & 96.6 & 93.4 & 99.8 & 99.0 & 34.0 & 80.2 & 100.0 & 75.8 & 51.4 & 86.8 &  \\
PyramidKV & 100.0 & 98.6 & 86.0 & 98.8 & 89.2 & 1.6 & 99.3 & 97.8 & 20.5 & 78.2 & 100.0 & 75.2 & 50.8 & 76.6 &  \\
DynamicKV & 100.0 & 98.0 & 100.0 & 98.6 & 96.8 & 21.0 & 99.7 & 98.8 & 33.0 & 80.5 & 100.0 & 75.6 & 51.4 & 81.0 &  \\
KeyDiff & 100.0 & 98.0 & 99.6 & 98.2 & 14.8 & 0.4 & 98.9 & 93.8 & 23.3 & 81.3 & 100.0 & 48.2 & 33.0 & 68.4 &  \\
ATP & 100.0 & 99.6 & 100.0 & 99.0 & 99.0 & 98.0 & 99.8 & 99.2 & 31.4 & 77.1 & 100.0 & 75.4 & 50.6 & 86.9 & 18.7 \\
\midrule
\multicolumn{16}{c}{\textit{Qwen3-30B-A3B-Instruct-2507-FP8, $\rho_{\max}=0.5$, context length = 32K}} \\
\midrule
Full Cache & 100.0 & 100.0 & 100.0 & 100.0 & 100.0 & 100.0 & 100.0 & 99.1 & 89.0 & 85.7 & 100.0 & 81.4 & 60.4 & 93.5 &  \\
Ada-SnapKV & 100.0 & 99.8 & 100.0 & 100.0 & 99.8 & 100.0 & 100.0 & 99.2 & 89.5 & 85.5 & 100.0 & 81.2 & 60.4 & 93.5 &  \\
Ada-PyramidKV & 100.0 & 100.0 & 80.6 & 100.0 & 79.6 & 89.0 & 100.0 & 98.5 & 73.2 & 82.0 & 100.0 & 81.8 & 60.0 & 88.1 &  \\
SnapKV & 100.0 & 99.8 & 100.0 & 100.0 & 99.6 & 99.6 & 100.0 & 99.0 & 89.8 & 85.3 & 100.0 & 81.6 & 60.2 & 93.5 &  \\
PyramidKV & 100.0 & 100.0 & 94.4 & 100.0 & 96.4 & 1.6 & 100.0 & 98.5 & 71.0 & 81.1 & 100.0 & 81.2 & 59.6 & 83.4 &  \\
DynamicKV & 100.0 & 99.6 & 99.8 & 100.0 & 99.8 & 54.2 & 100.0 & 99.0 & 86.4 & 83.9 & 100.0 & 80.6 & 60.4 & 89.5 &  \\
KeyDiff & 100.0 & 99.8 & 100.0 & 100.0 & 53.0 & 7.0 & 100.0 & 99.5 & 85.0 & 80.1 & 100.0 & 70.0 & 53.0 & 80.6 &  \\
ATP & 100.0 & 100.0 & 99.8 & 100.0 & 99.8 & 99.2 & 100.0 & 99.0 & 71.4 & 78.9 & 100.0 & 81.4 & 60.4 & 91.5 & 25.5 \\
\midrule
\multicolumn{16}{c}{\textit{Qwen3-30B-A3B-Instruct-2507-FP8, $\rho_{\max}=0.5$, context length = 64K}} \\
\midrule
Full Cache & 100.0 & 100.0 & 100.0 & 99.8 & 100.0 & 99.8 & 100.0 & 99.4 & 70.5 & 94.2 & 100.0 & 79.4 & 57.4 & 92.3 &  \\
Ada-SnapKV & 100.0 & 100.0 & 100.0 & 99.8 & 100.0 & 99.6 & 100.0 & 99.3 & 72.1 & 93.8 & 100.0 & 79.4 & 56.4 & 92.3 &  \\
Ada-PyramidKV & 100.0 & 100.0 & 91.2 & 99.8 & 89.6 & 95.4 & 100.0 & 99.3 & 56.2 & 92.4 & 100.0 & 79.0 & 56.6 & 89.2 &  \\
SnapKV & 100.0 & 100.0 & 100.0 & 99.8 & 100.0 & 99.4 & 100.0 & 99.5 & 71.7 & 94.2 & 100.0 & 78.8 & 57.0 & 92.3 &  \\
PyramidKV & 100.0 & 100.0 & 97.0 & 99.8 & 96.6 & 7.6 & 100.0 & 99.2 & 57.2 & 92.5 & 100.0 & 79.0 & 56.4 & 83.5 &  \\
DynamicKV & 100.0 & 100.0 & 100.0 & 99.8 & 100.0 & 73.4 & 100.0 & 99.3 & 71.4 & 93.7 & 100.0 & 79.4 & 57.0 & 90.3 &  \\
KeyDiff & 100.0 & 100.0 & 100.0 & 99.8 & 50.4 & 7.2 & 100.0 & 99.0 & 66.4 & 89.9 & 100.0 & 61.6 & 47.6 & 78.6 &  \\
ATP & 100.0 & 100.0 & 100.0 & 99.8 & 99.8 & 98.6 & 100.0 & 99.5 & 60.0 & 92.1 & 100.0 & 79.6 & 57.0 & 91.3 & 26.7 \\
\midrule
\multicolumn{16}{c}{\textit{Qwen3-30B-A3B-Instruct-2507-FP8, $\rho_{\max}=0.5$, context length = 128K}} \\
\midrule
Full Cache & 100.0 & 100.0 & 100.0 & 99.0 & 99.4 & 99.6 & 99.8 & 99.1 & 29.7 & 81.2 & 100.0 & 75.4 & 51.0 & 87.2 &  \\
Ada-SnapKV & 100.0 & 99.6 & 100.0 & 98.8 & 99.2 & 99.4 & 99.8 & 99.0 & 33.0 & 81.3 & 100.0 & 76.0 & 51.2 & 87.5 &  \\
Ada-PyramidKV & 100.0 & 99.8 & 92.2 & 99.0 & 91.0 & 94.6 & 99.8 & 98.8 & 26.4 & 79.5 & 100.0 & 76.0 & 52.0 & 85.3 &  \\
SnapKV & 100.0 & 99.6 & 100.0 & 99.0 & 99.0 & 98.2 & 99.8 & 98.8 & 32.2 & 80.9 & 100.0 & 75.4 & 50.6 & 87.2 &  \\
PyramidKV & 100.0 & 100.0 & 96.0 & 99.0 & 95.6 & 10.0 & 99.8 & 98.6 & 26.1 & 80.2 & 100.0 & 75.2 & 51.0 & 79.3 &  \\
DynamicKV & 100.0 & 98.8 & 100.0 & 99.2 & 98.8 & 75.6 & 99.8 & 98.9 & 32.4 & 81.1 & 100.0 & 75.2 & 52.2 & 85.5 &  \\
KeyDiff & 100.0 & 99.8 & 100.0 & 99.0 & 53.0 & 5.8 & 99.8 & 97.5 & 28.8 & 81.5 & 100.0 & 65.0 & 44.4 & 75.0 &  \\
ATP & 100.0 & 99.8 & 100.0 & 98.8 & 99.0 & 98.6 & 99.8 & 99.0 & 32.1 & 77.4 & 100.0 & 75.8 & 50.6 & 87.0 & 25.6 \\
\bottomrule
\end{tabular}
}
\end{table}

%% file: tables/ruler_per_model_mistral.tex
\begin{table}[t]
\caption{RULER accuracy (\%) per task for Mistral-7B-Instruct-v0.3. Ret.: ATP's realized KV retention (\%) in that block.}
\label{tab:ruler_mistral}
\centering
\scriptsize
\setlength{\tabcolsep}{2pt}
\resizebox{\ifdim\width>\textwidth \textwidth \else \width \fi}{!}{%
\begin{tabular}{lrrrrrrrrrrrrrrr}
\toprule
Method & S-NIAH-1 & S-NIAH-2 & S-NIAH-3 & MK-NIAH-1 & MK-NIAH-2 & MK-NIAH-3 & MQ-NIAH & MV-NIAH & CWE & FWE & VT & QA-1 & QA-2 & Avg. & Ret. \\
\midrule
\multicolumn{16}{c}{\textit{Mistral-7B-Instruct-v0.3, $\rho_{\max}=0.1$, context length = 32K}} \\
\midrule
Full Cache & 99.8 & 99.8 & 100.0 & 90.4 & 81.4 & 59.8 & 90.8 & 94.2 & 75.9 & 83.5 & 95.7 & 63.0 & 44.0 & 82.9 &  \\
Ada-SnapKV & 99.8 & 92.2 & 13.4 & 84.2 & 40.2 & 3.4 & 78.0 & 62.5 & 37.4 & 68.1 & 95.4 & 62.4 & 43.2 & 60.0 &  \\
Ada-PyramidKV & 99.8 & 93.4 & 7.8 & 84.2 & 37.6 & 2.2 & 80.1 & 74.8 & 27.5 & 63.1 & 95.6 & 61.8 & 43.4 & 59.3 &  \\
SnapKV & 99.8 & 93.8 & 12.2 & 84.4 & 38.2 & 1.4 & 80.8 & 58.1 & 50.8 & 67.6 & 94.3 & 62.6 & 43.4 & 60.6 &  \\
PyramidKV & 99.8 & 90.2 & 19.8 & 82.8 & 57.0 & 0.2 & 67.2 & 52.5 & 36.9 & 66.5 & 94.7 & 61.6 & 42.2 & 59.3 &  \\
DynamicKV & 99.8 & 89.4 & 21.6 & 81.0 & 61.8 & 0.0 & 63.1 & 47.5 & 43.9 & 71.7 & 94.1 & 62.4 & 42.4 & 59.9 &  \\
KeyDiff & 99.8 & 88.0 & 42.8 & 67.8 & 2.6 & 0.0 & 65.6 & 63.5 & 22.5 & 55.5 & 95.1 & 45.8 & 35.0 & 52.6 &  \\
ATP & 99.8 & 99.2 & 61.2 & 89.0 & 76.4 & 7.4 & 86.0 & 88.0 & 58.7 & 67.9 & 94.1 & 62.8 & 43.2 & 71.8 & 9.7 \\
\midrule
\multicolumn{16}{c}{\textit{Mistral-7B-Instruct-v0.3, $\rho_{\max}=0.25$, context length = 32K}} \\
\midrule
Full Cache & 99.8 & 99.8 & 100.0 & 90.4 & 81.4 & 59.8 & 90.8 & 94.2 & 75.9 & 83.5 & 95.7 & 63.0 & 44.0 & 82.9 &  \\
Ada-SnapKV & 99.8 & 98.6 & 61.2 & 88.8 & 57.6 & 16.4 & 87.2 & 87.1 & 72.9 & 74.4 & 95.8 & 63.8 & 43.2 & 72.8 &  \\
Ada-PyramidKV & 99.8 & 99.0 & 55.2 & 90.0 & 56.0 & 14.0 & 90.3 & 90.5 & 57.1 & 69.6 & 96.1 & 63.4 & 43.6 & 71.1 &  \\
SnapKV & 99.8 & 97.4 & 60.0 & 88.0 & 54.4 & 12.4 & 87.0 & 84.7 & 79.9 & 74.5 & 95.7 & 63.6 & 43.2 & 72.4 &  \\
PyramidKV & 99.8 & 95.8 & 71.8 & 86.8 & 71.6 & 0.8 & 84.5 & 84.0 & 60.9 & 72.3 & 95.8 & 63.2 & 42.8 & 71.5 &  \\
DynamicKV & 99.8 & 94.8 & 69.6 & 86.2 & 74.2 & 1.0 & 78.2 & 75.1 & 79.5 & 76.9 & 95.2 & 63.8 & 43.0 & 72.1 &  \\
KeyDiff & 99.8 & 98.0 & 80.2 & 88.0 & 8.0 & 0.4 & 92.4 & 93.3 & 53.5 & 65.6 & 94.8 & 50.4 & 40.8 & 66.6 &  \\
ATP & 99.8 & 99.8 & 96.0 & 89.4 & 77.6 & 20.8 & 89.8 & 91.1 & 78.4 & 71.3 & 94.3 & 62.2 & 43.2 & 78.0 & 23.0 \\
\midrule
\multicolumn{16}{c}{\textit{Mistral-7B-Instruct-v0.3, $\rho_{\max}=0.5$, context length = 32K}} \\
\midrule
Full Cache & 99.8 & 99.8 & 100.0 & 90.4 & 81.4 & 59.8 & 90.8 & 94.2 & 75.9 & 83.5 & 95.7 & 63.0 & 44.0 & 82.9 &  \\
Ada-SnapKV & 99.8 & 99.6 & 94.2 & 90.8 & 72.8 & 36.0 & 90.2 & 91.6 & 77.2 & 78.1 & 96.2 & 62.6 & 44.0 & 79.5 &  \\
Ada-PyramidKV & 99.8 & 99.8 & 88.8 & 90.6 & 71.4 & 35.6 & 91.1 & 94.4 & 67.7 & 75.3 & 95.8 & 63.4 & 43.4 & 78.2 &  \\
SnapKV & 99.8 & 99.2 & 91.6 & 89.6 & 71.6 & 33.6 & 90.2 & 89.5 & 81.2 & 79.9 & 96.0 & 63.2 & 43.6 & 79.2 &  \\
PyramidKV & 99.8 & 99.8 & 95.2 & 91.0 & 79.8 & 13.0 & 91.8 & 94.3 & 68.3 & 76.8 & 95.5 & 63.0 & 43.4 & 77.8 &  \\
DynamicKV & 99.8 & 99.0 & 96.0 & 89.6 & 79.2 & 19.4 & 89.1 & 91.3 & 82.0 & 81.3 & 95.8 & 62.8 & 43.6 & 79.2 &  \\
KeyDiff & 99.8 & 99.6 & 99.8 & 89.6 & 29.2 & 6.2 & 93.0 & 94.8 & 67.8 & 75.9 & 95.5 & 57.6 & 41.6 & 73.1 &  \\
ATP & 99.8 & 99.8 & 99.2 & 89.4 & 79.8 & 25.8 & 90.9 & 94.1 & 80.2 & 72.7 & 95.1 & 62.2 & 43.0 & 79.4 & 35.8 \\
\bottomrule
\end{tabular}
}
\end{table}

%% file: tables/ruler_per_model_qwen3_8b.tex
\begin{table}[t]
\caption{RULER accuracy (\%) per task for Qwen3-8B. Ret.: ATP's realized KV retention (\%) in that block.}
\label{tab:ruler_qwen3_8b}
\centering
\scriptsize
\setlength{\tabcolsep}{2pt}
\resizebox{\ifdim\width>\textwidth \textwidth \else \width \fi}{!}{%
\begin{tabular}{lrrrrrrrrrrrrrrr}
\toprule
Method & S-NIAH-1 & S-NIAH-2 & S-NIAH-3 & MK-NIAH-1 & MK-NIAH-2 & MK-NIAH-3 & MQ-NIAH & MV-NIAH & CWE & FWE & VT & QA-1 & QA-2 & Avg. & Ret. \\
\midrule
\multicolumn{16}{c}{\textit{Qwen3-8B, $\rho_{\max}=0.1$, context length = 32K}} \\
\midrule
Full Cache & 100.0 & 100.0 & 100.0 & 99.2 & 97.6 & 99.0 & 99.8 & 98.9 & 82.8 & 85.9 & 100.0 & 72.8 & 54.6 & 91.6 &  \\
Ada-SnapKV & 100.0 & 100.0 & 47.4 & 99.2 & 95.8 & 65.4 & 99.7 & 98.2 & 43.8 & 75.2 & 99.9 & 71.2 & 54.0 & 80.8 &  \\
Ada-PyramidKV & 100.0 & 100.0 & 13.0 & 99.2 & 91.4 & 59.2 & 99.7 & 98.7 & 19.0 & 73.9 & 99.9 & 72.0 & 53.4 & 75.3 &  \\
SnapKV & 100.0 & 100.0 & 44.4 & 99.2 & 95.2 & 53.6 & 99.7 & 97.8 & 49.6 & 75.1 & 99.9 & 71.2 & 53.6 & 80.0 &  \\
PyramidKV & 100.0 & 100.0 & 8.4 & 99.2 & 74.2 & 0.2 & 89.6 & 94.5 & 15.7 & 74.3 & 99.9 & 69.0 & 52.2 & 67.5 &  \\
DynamicKV & 100.0 & 100.0 & 11.0 & 99.2 & 78.8 & 0.0 & 84.2 & 90.9 & 26.2 & 75.6 & 99.9 & 69.0 & 52.6 & 68.3 &  \\
KeyDiff & 100.0 & 42.6 & 45.6 & 52.0 & 4.8 & 0.4 & 22.3 & 38.5 & 15.9 & 57.4 & 81.7 & 29.4 & 21.8 & 39.4 &  \\
ATP & 100.0 & 100.0 & 62.6 & 99.2 & 96.8 & 67.6 & 99.7 & 99.5 & 38.3 & 74.0 & 100.0 & 71.8 & 54.4 & 81.8 & 9.3 \\
\midrule
\multicolumn{16}{c}{\textit{Qwen3-8B, $\rho_{\max}=0.25$, context length = 32K}} \\
\midrule
Full Cache & 100.0 & 100.0 & 100.0 & 99.2 & 97.6 & 99.0 & 99.8 & 98.9 & 82.8 & 85.9 & 100.0 & 72.8 & 54.6 & 91.6 &  \\
Ada-SnapKV & 100.0 & 100.0 & 98.8 & 99.2 & 96.6 & 95.2 & 99.6 & 99.4 & 78.9 & 79.8 & 100.0 & 73.0 & 53.8 & 90.3 &  \\
Ada-PyramidKV & 100.0 & 100.0 & 89.2 & 99.2 & 97.0 & 95.2 & 99.7 & 99.5 & 52.1 & 77.4 & 100.0 & 72.2 & 54.0 & 87.3 &  \\
SnapKV & 100.0 & 100.0 & 98.8 & 99.2 & 97.4 & 86.4 & 99.7 & 99.4 & 80.7 & 78.8 & 100.0 & 72.4 & 53.6 & 89.7 &  \\
PyramidKV & 100.0 & 100.0 & 69.8 & 99.2 & 91.6 & 4.0 & 98.3 & 99.3 & 41.2 & 77.6 & 100.0 & 71.4 & 54.6 & 77.5 &  \\
DynamicKV & 100.0 & 100.0 & 89.4 & 99.2 & 92.2 & 10.8 & 98.5 & 99.2 & 65.5 & 79.1 & 100.0 & 70.4 & 54.0 & 81.4 &  \\
KeyDiff & 100.0 & 91.0 & 93.0 & 91.2 & 34.0 & 5.0 & 80.3 & 88.8 & 63.3 & 70.6 & 99.0 & 47.2 & 35.4 & 69.1 &  \\
ATP & 100.0 & 100.0 & 91.2 & 99.2 & 97.6 & 88.2 & 99.8 & 99.5 & 56.2 & 76.1 & 99.9 & 72.6 & 55.0 & 87.3 & 19.6 \\
\midrule
\multicolumn{16}{c}{\textit{Qwen3-8B, $\rho_{\max}=0.5$, context length = 32K}} \\
\midrule
Full Cache & 100.0 & 100.0 & 100.0 & 99.2 & 97.6 & 99.0 & 99.8 & 98.9 & 82.8 & 85.9 & 100.0 & 72.8 & 54.6 & 91.6 &  \\
Ada-SnapKV & 100.0 & 100.0 & 100.0 & 99.2 & 97.4 & 98.8 & 99.7 & 99.1 & 84.1 & 83.5 & 100.0 & 73.2 & 55.0 & 91.5 &  \\
Ada-PyramidKV & 100.0 & 100.0 & 99.8 & 99.2 & 97.6 & 99.0 & 99.7 & 99.0 & 66.1 & 80.5 & 100.0 & 73.4 & 54.8 & 89.9 &  \\
SnapKV & 100.0 & 100.0 & 100.0 & 99.2 & 97.4 & 98.2 & 99.7 & 99.2 & 84.9 & 82.8 & 100.0 & 72.8 & 55.2 & 91.5 &  \\
PyramidKV & 100.0 & 100.0 & 94.4 & 99.2 & 96.4 & 25.4 & 99.5 & 99.0 & 61.9 & 80.0 & 100.0 & 72.6 & 54.6 & 83.3 &  \\
DynamicKV & 100.0 & 100.0 & 99.6 & 99.2 & 96.8 & 62.6 & 99.7 & 99.0 & 84.9 & 83.3 & 100.0 & 72.0 & 54.2 & 88.6 &  \\
KeyDiff & 100.0 & 100.0 & 99.6 & 98.6 & 76.4 & 24.8 & 98.8 & 95.2 & 79.9 & 79.3 & 99.6 & 60.4 & 46.2 & 81.4 &  \\
ATP & 100.0 & 100.0 & 93.0 & 99.2 & 97.6 & 96.4 & 99.8 & 99.3 & 56.9 & 76.5 & 100.0 & 73.2 & 54.4 & 88.2 & 28.0 \\
\bottomrule
\end{tabular}
}
\end{table}

%% file: tables/lb_per_model_llama.tex
\begin{table}[t]
\caption{LongBench results for Llama-3.1-8B-Instruct. Averages are over all 16 datasets. Ret.: ATP's mean realized KV retention (\%) over the 16 datasets.}
\label{tab:lb_llama}
\centering
\scriptsize
\setlength{\tabcolsep}{2pt}
\resizebox{\ifdim\width>\textwidth \textwidth \else \width \fi}{!}{%
\begin{tabular}{lrrrrrrrrrrrrrrrrrr}
\toprule
 & \multicolumn{3}{c}{Single-Doc QA} & \multicolumn{3}{c}{Multi-Doc QA} & \multicolumn{3}{c}{Summarization} & \multicolumn{3}{c}{Few-shot} & \multicolumn{2}{c}{Synthetic} & \multicolumn{2}{c}{Code} & \multirow{2}{*}{Avg.} & \multirow{2}{*}{Ret.} \\
\cmidrule(lr){2-4} \cmidrule(lr){5-7} \cmidrule(lr){8-10} \cmidrule(lr){11-13} \cmidrule(lr){14-15} \cmidrule(lr){16-17}
Method & NrtvQA & Qasper & MF-en & HotpotQA & 2WikiMQA & MuSiQue & GovRep & QMSum & MultiNews & TREC & TriviaQA & SAMSum & PCount & PRe & LCC & RB-P & & \\
\midrule
Full Cache & 29.20 & 45.07 & 55.85 & 57.74 & 48.42 & 32.80 & 34.55 & 25.49 & 26.66 & 65.00 & 90.36 & 39.15 & 10.54 & 99.50 & 54.18 & 54.45 & 48.06 &  \\
\midrule
\multicolumn{19}{l}{\textit{$\rho_{\max}=0.1$}}\\
Ada-SnapKV & 29.30 & 39.29 & 55.35 & 57.39 & 47.20 & 32.37 & 26.29 & 24.80 & 21.05 & 64.00 & 89.95 & 37.69 & 9.74 & 99.50 & 51.15 & 52.96 & 46.13 &  \\
Ada-PyramidKV & 30.11 & 39.84 & 55.52 & 57.52 & 47.44 & 32.77 & 26.33 & 24.59 & 20.93 & 64.50 & 90.16 & 37.62 & 9.86 & 99.50 & 48.17 & 51.95 & 46.05 &  \\
SnapKV & 29.31 & 38.40 & 54.94 & 57.59 & 47.90 & 31.98 & 26.26 & 24.98 & 20.67 & 62.50 & 89.85 & 37.45 & 9.71 & 99.50 & 51.53 & 51.61 & 45.89 &  \\
PyramidKV & 29.62 & 40.72 & 55.29 & 58.14 & 47.85 & 33.15 & 26.85 & 24.81 & 21.14 & 64.00 & 90.43 & 38.35 & 9.93 & 99.50 & 48.52 & 52.17 & 46.28 &  \\
DynamicKV & 29.74 & 38.62 & 56.27 & 57.05 & 46.65 & 32.43 & 26.08 & 24.44 & 20.43 & 64.00 & 90.65 & 38.62 & 9.65 & 99.50 & 51.01 & 52.25 & 46.09 &  \\
KeyDiff & 28.84 & 32.43 & 42.69 & 54.12 & 41.34 & 29.38 & 25.38 & 23.67 & 20.65 & 62.00 & 87.30 & 26.94 & 10.02 & 78.50 & 38.63 & 38.70 & 40.04 &  \\
ATP & 29.67 & 40.81 & 54.34 & 56.91 & 45.19 & 32.14 & 25.34 & 24.83 & 12.20 & 63.50 & 89.77 & 38.08 & 9.73 & 99.50 & 46.34 & 53.16 & 45.09 & 9.3 \\
\midrule
\multicolumn{19}{l}{\textit{$\rho_{\max}=0.25$}}\\
Ada-SnapKV & 29.44 & 43.65 & 55.21 & 57.59 & 48.12 & 32.65 & 30.11 & 25.08 & 23.35 & 65.00 & 90.58 & 38.41 & 9.75 & 99.50 & 54.11 & 54.12 & 47.29 &  \\
Ada-PyramidKV & 29.94 & 43.47 & 55.11 & 57.55 & 48.48 & 32.90 & 29.78 & 25.27 & 23.16 & 65.00 & 90.41 & 38.52 & 9.88 & 99.50 & 53.54 & 53.97 & 47.28 &  \\
SnapKV & 28.97 & 43.57 & 55.86 & 57.95 & 47.84 & 32.98 & 30.12 & 24.88 & 23.04 & 65.00 & 90.42 & 38.32 & 9.69 & 99.50 & 54.60 & 53.91 & 47.29 &  \\
PyramidKV & 29.59 & 45.31 & 56.91 & 57.65 & 48.33 & 32.62 & 30.04 & 24.76 & 23.44 & 64.50 & 90.41 & 38.84 & 9.69 & 99.50 & 54.16 & 52.95 & 47.42 &  \\
DynamicKV & 29.26 & 43.79 & 56.43 & 57.59 & 47.85 & 32.86 & 30.17 & 24.95 & 23.49 & 65.00 & 90.45 & 39.00 & 10.55 & 99.50 & 54.26 & 53.44 & 47.41 &  \\
KeyDiff & 29.03 & 38.89 & 52.21 & 57.38 & 43.65 & 30.61 & 29.50 & 24.83 & 23.53 & 63.00 & 89.70 & 35.81 & 9.64 & 99.50 & 43.15 & 47.28 & 44.86 &  \\
ATP & 29.90 & 43.90 & 55.89 & 56.88 & 48.70 & 32.60 & 27.29 & 25.31 & 21.65 & 64.50 & 90.41 & 38.87 & 9.90 & 99.50 & 54.92 & 53.85 & 47.13 & 18.9 \\
\midrule
\multicolumn{19}{l}{\textit{$\rho_{\max}=0.5$}}\\
Ada-SnapKV & 28.79 & 45.13 & 56.69 & 57.62 & 48.21 & 32.83 & 32.37 & 25.53 & 25.13 & 65.00 & 90.41 & 38.87 & 10.07 & 99.50 & 53.71 & 54.71 & 47.79 &  \\
Ada-PyramidKV & 29.22 & 44.64 & 56.73 & 57.66 & 48.54 & 33.02 & 32.69 & 25.31 & 24.90 & 65.00 & 90.37 & 38.50 & 10.53 & 99.50 & 55.27 & 53.96 & 47.86 &  \\
SnapKV & 28.91 & 45.27 & 56.34 & 57.53 & 48.70 & 32.81 & 32.55 & 25.55 & 25.31 & 65.00 & 90.58 & 38.73 & 10.53 & 99.50 & 53.95 & 54.52 & 47.86 &  \\
PyramidKV & 29.06 & 44.87 & 56.81 & 57.86 & 48.17 & 33.25 & 32.96 & 25.23 & 25.31 & 65.00 & 90.37 & 38.75 & 10.55 & 99.50 & 55.19 & 54.33 & 47.95 &  \\
DynamicKV & 28.83 & 45.29 & 56.00 & 57.77 & 48.89 & 33.06 & 33.36 & 25.47 & 25.35 & 65.00 & 90.41 & 39.05 & 10.05 & 99.50 & 54.12 & 54.96 & 47.94 &  \\
KeyDiff & 29.55 & 42.24 & 55.39 & 56.64 & 47.03 & 31.47 & 32.36 & 25.36 & 25.58 & 65.00 & 90.41 & 38.80 & 10.54 & 99.50 & 50.79 & 52.40 & 47.07 &  \\
ATP & 29.53 & 44.08 & 55.93 & 57.24 & 48.62 & 32.85 & 27.85 & 24.93 & 22.61 & 65.00 & 90.45 & 38.92 & 9.92 & 99.50 & 54.55 & 53.53 & 47.22 & 24.5 \\
\bottomrule
\end{tabular}
}
\end{table}

%% file: tables/lb_per_model_qwen3_30b.tex
\begin{table}[t]
\caption{LongBench results for Qwen3-30B-A3B-Instruct-2507-FP8. Averages are over all 16 datasets. Ret.: ATP's mean realized KV retention (\%) over the 16 datasets.}
\label{tab:lb_qwen3_30b}
\centering
\scriptsize
\setlength{\tabcolsep}{2pt}
\resizebox{\ifdim\width>\textwidth \textwidth \else \width \fi}{!}{%
\begin{tabular}{lrrrrrrrrrrrrrrrrrr}
\toprule
 & \multicolumn{3}{c}{Single-Doc QA} & \multicolumn{3}{c}{Multi-Doc QA} & \multicolumn{3}{c}{Summarization} & \multicolumn{3}{c}{Few-shot} & \multicolumn{2}{c}{Synthetic} & \multicolumn{2}{c}{Code} & \multirow{2}{*}{Avg.} & \multirow{2}{*}{Ret.} \\
\cmidrule(lr){2-4} \cmidrule(lr){5-7} \cmidrule(lr){8-10} \cmidrule(lr){11-13} \cmidrule(lr){14-15} \cmidrule(lr){16-17}
Method & NrtvQA & Qasper & MF-en & HotpotQA & 2WikiMQA & MuSiQue & GovRep & QMSum & MultiNews & TREC & TriviaQA & SAMSum & PCount & PRe & LCC & RB-P & & \\
\midrule
Full Cache & 31.86 & 43.75 & 54.42 & 63.56 & 54.20 & 32.28 & 31.32 & 22.19 & 23.44 & 78.00 & 91.14 & 41.12 & 16.50 & 100.00 & 73.77 & 71.68 & 51.83 &  \\
\midrule
\multicolumn{19}{l}{\textit{$\rho_{\max}=0.1$}}\\
Ada-SnapKV & 32.99 & 40.06 & 51.55 & 63.92 & 54.95 & 32.33 & 27.85 & 21.75 & 18.32 & 76.50 & 91.14 & 40.18 & 16.50 & 100.00 & 65.43 & 66.66 & 50.01 &  \\
Ada-PyramidKV & 31.88 & 35.09 & 50.63 & 63.09 & 53.90 & 31.70 & 25.64 & 21.41 & 17.50 & 73.50 & 91.21 & 39.08 & 15.00 & 100.00 & 53.34 & 55.47 & 47.40 &  \\
SnapKV & 31.98 & 40.44 & 53.55 & 63.76 & 54.33 & 32.07 & 27.54 & 21.81 & 18.36 & 77.00 & 91.31 & 39.19 & 15.50 & 100.00 & 65.14 & 67.06 & 49.94 &  \\
PyramidKV & 32.41 & 36.98 & 51.83 & 63.21 & 53.75 & 31.23 & 26.24 & 21.05 & 17.63 & 77.50 & 91.39 & 39.25 & 16.50 & 100.00 & 59.26 & 59.17 & 48.59 &  \\
DynamicKV & 32.00 & 39.53 & 53.10 & 64.03 & 54.03 & 31.74 & 27.02 & 21.44 & 18.14 & 78.00 & 91.14 & 40.51 & 16.00 & 100.00 & 64.62 & 67.40 & 49.92 &  \\
KeyDiff & 27.81 & 20.94 & 25.63 & 45.26 & 30.45 & 20.03 & 20.55 & 17.56 & 14.89 & 63.25 & 58.35 & 11.69 & 14.00 & 70.50 & 34.64 & 32.07 & 31.73 &  \\
ATP & 31.89 & 40.02 & 51.78 & 63.63 & 54.36 & 31.60 & 26.93 & 22.43 & 13.75 & 77.00 & 91.31 & 38.55 & 17.00 & 100.00 & 62.35 & 67.56 & 49.39 & 9.4 \\
\midrule
\multicolumn{19}{l}{\textit{$\rho_{\max}=0.25$}}\\
Ada-SnapKV & 32.49 & 42.14 & 51.95 & 64.12 & 54.38 & 31.51 & 30.34 & 22.42 & 20.58 & 78.00 & 91.14 & 40.35 & 16.50 & 100.00 & 71.96 & 70.16 & 51.13 &  \\
Ada-PyramidKV & 31.55 & 38.45 & 51.84 & 63.03 & 54.15 & 31.73 & 28.21 & 21.42 & 19.21 & 77.00 & 91.14 & 39.84 & 16.00 & 100.00 & 60.29 & 63.70 & 49.22 &  \\
SnapKV & 32.00 & 42.87 & 52.94 & 64.18 & 54.40 & 31.80 & 30.37 & 22.34 & 20.83 & 78.00 & 91.31 & 39.72 & 16.00 & 100.00 & 71.96 & 70.20 & 51.18 &  \\
PyramidKV & 31.70 & 40.53 & 52.73 & 63.51 & 53.58 & 31.64 & 28.70 & 21.20 & 19.71 & 77.50 & 91.31 & 40.35 & 16.50 & 100.00 & 65.07 & 65.55 & 49.97 &  \\
DynamicKV & 31.81 & 42.27 & 52.38 & 63.55 & 54.22 & 31.47 & 29.86 & 21.92 & 20.73 & 78.00 & 91.31 & 40.56 & 15.50 & 100.00 & 71.54 & 70.36 & 50.97 &  \\
KeyDiff & 31.78 & 28.27 & 39.27 & 57.18 & 45.27 & 26.90 & 28.33 & 21.27 & 20.21 & 74.00 & 85.85 & 24.55 & 14.00 & 99.00 & 49.34 & 44.79 & 43.13 &  \\
ATP & 31.92 & 42.08 & 52.57 & 64.12 & 54.35 & 31.47 & 28.43 & 22.59 & 19.68 & 78.00 & 91.14 & 39.22 & 15.50 & 100.00 & 71.89 & 69.23 & 50.76 & 19.0 \\
\midrule
\multicolumn{19}{l}{\textit{$\rho_{\max}=0.5$}}\\
Ada-SnapKV & 31.77 & 43.44 & 53.74 & 63.49 & 54.47 & 31.70 & 31.16 & 22.06 & 22.34 & 78.00 & 91.14 & 40.57 & 16.50 & 100.00 & 73.54 & 72.02 & 51.62 &  \\
Ada-PyramidKV & 31.85 & 41.35 & 53.19 & 63.42 & 54.13 & 32.18 & 29.23 & 21.82 & 20.58 & 77.00 & 91.31 & 40.36 & 16.00 & 100.00 & 64.67 & 68.60 & 50.36 &  \\
SnapKV & 31.25 & 43.44 & 53.66 & 63.53 & 54.34 & 31.86 & 31.20 & 21.98 & 22.38 & 78.00 & 91.31 & 40.25 & 16.00 & 100.00 & 73.60 & 71.82 & 51.54 &  \\
PyramidKV & 32.11 & 42.27 & 53.28 & 63.53 & 54.43 & 32.18 & 29.85 & 21.65 & 20.76 & 78.00 & 91.14 & 39.81 & 16.50 & 100.00 & 68.46 & 69.18 & 50.82 &  \\
DynamicKV & 31.68 & 43.44 & 53.48 & 63.48 & 54.12 & 32.14 & 31.32 & 22.20 & 22.29 & 78.00 & 91.14 & 40.68 & 17.00 & 100.00 & 73.41 & 72.05 & 51.65 &  \\
KeyDiff & 31.62 & 40.11 & 48.51 & 62.94 & 52.56 & 31.00 & 29.69 & 22.13 & 22.15 & 76.50 & 90.74 & 36.56 & 15.50 & 100.00 & 63.14 & 60.08 & 48.95 &  \\
ATP & 32.23 & 42.01 & 53.47 & 63.75 & 54.36 & 31.85 & 28.65 & 22.54 & 20.18 & 78.00 & 91.31 & 40.04 & 16.50 & 100.00 & 71.77 & 69.43 & 51.01 & 25.1 \\
\bottomrule
\end{tabular}
}
\end{table}

%% file: tables/lb_per_model_mistral.tex
\begin{table}[t]
\caption{LongBench results for Mistral-7B-Instruct-v0.3. Averages are over all 16 datasets. Ret.: ATP's mean realized KV retention (\%) over the 16 datasets.}
\label{tab:lb_mistral}
\centering
\scriptsize
\setlength{\tabcolsep}{2pt}
\resizebox{\ifdim\width>\textwidth \textwidth \else \width \fi}{!}{%
\begin{tabular}{lrrrrrrrrrrrrrrrrrr}
\toprule
 & \multicolumn{3}{c}{Single-Doc QA} & \multicolumn{3}{c}{Multi-Doc QA} & \multicolumn{3}{c}{Summarization} & \multicolumn{3}{c}{Few-shot} & \multicolumn{2}{c}{Synthetic} & \multicolumn{2}{c}{Code} & \multirow{2}{*}{Avg.} & \multirow{2}{*}{Ret.} \\
\cmidrule(lr){2-4} \cmidrule(lr){5-7} \cmidrule(lr){8-10} \cmidrule(lr){11-13} \cmidrule(lr){14-15} \cmidrule(lr){16-17}
Method & NrtvQA & Qasper & MF-en & HotpotQA & 2WikiMQA & MuSiQue & GovRep & QMSum & MultiNews & TREC & TriviaQA & SAMSum & PCount & PRe & LCC & RB-P & & \\
\midrule
Full Cache & 27.43 & 37.67 & 49.62 & 51.40 & 38.75 & 28.71 & 33.72 & 25.62 & 26.52 & 61.00 & 88.07 & 45.15 & 7.00 & 97.50 & 43.36 & 47.91 & 44.34 &  \\
\midrule
\multicolumn{19}{l}{\textit{$\rho_{\max}=0.1$}}\\
Ada-SnapKV & 27.01 & 33.02 & 50.16 & 50.32 & 35.54 & 27.89 & 27.00 & 24.73 & 21.46 & 58.00 & 88.74 & 44.24 & 5.00 & 98.50 & 37.47 & 45.05 & 42.13 &  \\
Ada-PyramidKV & 26.70 & 33.16 & 48.86 & 50.76 & 37.11 & 27.48 & 26.53 & 24.59 & 21.18 & 58.00 & 88.69 & 44.80 & 5.50 & 97.50 & 35.90 & 44.22 & 41.94 &  \\
SnapKV & 27.50 & 33.45 & 49.28 & 49.79 & 35.17 & 27.93 & 26.74 & 24.89 & 21.30 & 58.00 & 88.74 & 44.35 & 6.00 & 98.50 & 38.03 & 44.85 & 42.16 &  \\
PyramidKV & 27.48 & 34.59 & 49.42 & 51.03 & 36.43 & 26.96 & 27.56 & 24.52 & 21.40 & 58.00 & 88.57 & 44.49 & 6.50 & 97.00 & 36.02 & 44.58 & 42.16 &  \\
DynamicKV & 27.77 & 32.99 & 49.49 & 50.48 & 36.83 & 27.06 & 27.30 & 24.68 & 21.97 & 58.50 & 88.74 & 43.95 & 6.50 & 97.50 & 37.83 & 44.61 & 42.26 &  \\
KeyDiff & 25.09 & 27.69 & 38.46 & 46.74 & 28.67 & 24.65 & 25.48 & 22.89 & 21.59 & 54.00 & 82.56 & 33.98 & 4.50 & 51.50 & 31.62 & 36.43 & 34.74 &  \\
ATP & 27.85 & 34.24 & 49.87 & 50.61 & 36.19 & 27.07 & 25.58 & 24.24 & 16.81 & 59.50 & 88.69 & 44.08 & 5.50 & 98.00 & 40.16 & 46.32 & 42.17 & 9.6 \\
\midrule
\multicolumn{19}{l}{\textit{$\rho_{\max}=0.25$}}\\
Ada-SnapKV & 27.48 & 36.09 & 49.11 & 51.82 & 37.83 & 27.95 & 30.53 & 25.55 & 23.73 & 60.50 & 88.53 & 44.82 & 5.00 & 97.50 & 41.27 & 47.15 & 43.43 &  \\
Ada-PyramidKV & 27.47 & 36.79 & 49.57 & 51.50 & 38.15 & 28.19 & 29.71 & 25.10 & 23.57 & 60.50 & 88.28 & 44.79 & 6.50 & 97.50 & 39.77 & 46.51 & 43.37 &  \\
SnapKV & 26.92 & 36.19 & 49.57 & 51.67 & 38.09 & 28.09 & 30.44 & 25.21 & 23.64 & 59.50 & 88.53 & 44.75 & 6.00 & 97.50 & 41.18 & 46.94 & 43.39 &  \\
PyramidKV & 27.03 & 36.22 & 49.27 & 50.93 & 37.90 & 27.98 & 30.38 & 25.23 & 23.58 & 60.00 & 88.28 & 45.02 & 6.00 & 97.50 & 39.30 & 46.20 & 43.18 &  \\
DynamicKV & 27.83 & 35.83 & 49.82 & 51.57 & 37.81 & 28.24 & 30.38 & 25.34 & 23.78 & 60.00 & 88.57 & 45.20 & 6.50 & 98.50 & 41.20 & 47.17 & 43.61 &  \\
KeyDiff & 25.36 & 33.24 & 44.39 & 49.80 & 34.33 & 25.90 & 29.33 & 23.77 & 24.08 & 60.50 & 86.18 & 42.99 & 5.00 & 88.00 & 36.22 & 43.03 & 40.76 &  \\
ATP & 27.20 & 35.82 & 49.65 & 50.85 & 37.20 & 28.62 & 27.95 & 25.64 & 22.40 & 61.00 & 88.74 & 44.61 & 6.00 & 98.00 & 41.05 & 46.99 & 43.23 & 20.5 \\
\midrule
\multicolumn{19}{l}{\textit{$\rho_{\max}=0.5$}}\\
Ada-SnapKV & 27.32 & 38.14 & 49.62 & 51.30 & 38.26 & 28.44 & 33.15 & 26.20 & 25.29 & 61.00 & 88.32 & 45.51 & 7.00 & 97.50 & 42.83 & 47.80 & 44.23 &  \\
Ada-PyramidKV & 26.78 & 38.29 & 49.37 & 51.47 & 38.78 & 28.75 & 32.68 & 25.48 & 24.95 & 61.00 & 88.03 & 45.08 & 7.00 & 97.50 & 42.46 & 47.33 & 44.06 &  \\
SnapKV & 27.43 & 36.89 & 50.33 & 51.60 & 38.24 & 28.46 & 32.87 & 25.85 & 25.11 & 61.00 & 88.28 & 45.45 & 6.50 & 97.50 & 43.06 & 47.51 & 44.13 &  \\
PyramidKV & 27.62 & 38.51 & 49.88 & 51.27 & 38.15 & 28.37 & 32.58 & 25.65 & 25.14 & 60.00 & 88.28 & 45.40 & 7.00 & 97.50 & 42.34 & 47.39 & 44.07 &  \\
DynamicKV & 27.71 & 36.79 & 50.08 & 51.27 & 38.59 & 28.57 & 33.09 & 25.17 & 25.22 & 60.50 & 88.07 & 45.21 & 7.00 & 97.50 & 42.69 & 47.78 & 44.08 &  \\
KeyDiff & 26.26 & 36.27 & 49.21 & 50.48 & 37.83 & 28.10 & 32.29 & 24.73 & 25.39 & 61.00 & 88.24 & 45.60 & 6.00 & 97.50 & 41.14 & 46.34 & 43.52 &  \\
ATP & 27.57 & 36.51 & 49.96 & 51.10 & 37.74 & 28.49 & 27.98 & 25.35 & 23.48 & 61.00 & 88.49 & 44.93 & 7.00 & 98.00 & 41.08 & 46.84 & 43.47 & 28.6 \\
\bottomrule
\end{tabular}
}
\end{table}

%% file: tables/lb_per_model_qwen3_8b.tex
\begin{table}[t]
\caption{LongBench results for Qwen3-8B. Averages are over all 16 datasets. Ret.: ATP's mean realized KV retention (\%) over the 16 datasets.}
\label{tab:lb_qwen3_8b}
\centering
\scriptsize
\setlength{\tabcolsep}{2pt}
\resizebox{\ifdim\width>\textwidth \textwidth \else \width \fi}{!}{%
\begin{tabular}{lrrrrrrrrrrrrrrrrrr}
\toprule
 & \multicolumn{3}{c}{Single-Doc QA} & \multicolumn{3}{c}{Multi-Doc QA} & \multicolumn{3}{c}{Summarization} & \multicolumn{3}{c}{Few-shot} & \multicolumn{2}{c}{Synthetic} & \multicolumn{2}{c}{Code} & \multirow{2}{*}{Avg.} & \multirow{2}{*}{Ret.} \\
\cmidrule(lr){2-4} \cmidrule(lr){5-7} \cmidrule(lr){8-10} \cmidrule(lr){11-13} \cmidrule(lr){14-15} \cmidrule(lr){16-17}
Method & NrtvQA & Qasper & MF-en & HotpotQA & 2WikiMQA & MuSiQue & GovRep & QMSum & MultiNews & TREC & TriviaQA & SAMSum & PCount & PRe & LCC & RB-P & & \\
\midrule
Full Cache & 26.15 & 48.21 & 53.38 & 58.90 & 43.37 & 36.41 & 33.41 & 24.09 & 24.89 & 71.00 & 88.54 & 40.64 & 4.60 & 100.00 & 63.73 & 61.57 & 48.68 &  \\
\midrule
\multicolumn{19}{l}{\textit{$\rho_{\max}=0.1$}}\\
Ada-SnapKV & 26.72 & 43.36 & 53.06 & 57.98 & 43.06 & 35.66 & 27.55 & 23.61 & 18.26 & 69.50 & 89.04 & 40.01 & 4.28 & 100.00 & 55.91 & 57.72 & 46.61 &  \\
Ada-PyramidKV & 26.39 & 41.86 & 52.59 & 57.99 & 42.18 & 36.49 & 26.41 & 23.29 & 16.87 & 68.00 & 89.04 & 39.49 & 4.28 & 100.00 & 48.76 & 54.18 & 45.49 &  \\
SnapKV & 26.51 & 42.73 & 52.79 & 57.52 & 42.45 & 36.82 & 27.32 & 23.45 & 18.10 & 69.00 & 89.04 & 40.18 & 4.68 & 100.00 & 55.41 & 56.94 & 46.43 &  \\
PyramidKV & 25.97 & 40.28 & 49.14 & 58.79 & 40.91 & 34.95 & 26.69 & 22.80 & 17.87 & 67.00 & 87.53 & 38.97 & 4.71 & 100.00 & 53.93 & 56.34 & 45.37 &  \\
DynamicKV & 26.19 & 40.55 & 49.60 & 57.99 & 41.55 & 35.90 & 25.94 & 23.01 & 17.93 & 68.00 & 86.98 & 39.28 & 4.87 & 100.00 & 55.77 & 56.74 & 45.64 &  \\
KeyDiff & 18.81 & 17.56 & 17.03 & 34.53 & 17.98 & 17.02 & 18.46 & 16.87 & 6.45 & 55.00 & 45.29 & 12.67 & 3.90 & 85.50 & 11.28 & 16.70 & 24.69 &  \\
ATP & 25.13 & 43.75 & 52.55 & 58.72 & 42.81 & 38.01 & 25.88 & 23.38 & 15.09 & 70.50 & 89.04 & 40.62 & 4.36 & 100.00 & 54.58 & 59.47 & 46.49 & 9.6 \\
\midrule
\multicolumn{19}{l}{\textit{$\rho_{\max}=0.25$}}\\
Ada-SnapKV & 25.89 & 45.86 & 52.89 & 58.94 & 43.22 & 36.58 & 31.20 & 24.05 & 21.44 & 71.00 & 88.79 & 40.87 & 4.27 & 100.00 & 61.24 & 59.74 & 47.87 &  \\
Ada-PyramidKV & 26.24 & 43.78 & 52.62 & 57.96 & 42.95 & 36.71 & 29.40 & 23.82 & 20.16 & 71.00 & 88.79 & 40.30 & 4.41 & 100.00 & 56.79 & 57.95 & 47.05 &  \\
SnapKV & 26.31 & 46.00 & 53.22 & 58.94 & 42.87 & 36.21 & 30.71 & 23.64 & 21.19 & 70.50 & 88.79 & 40.66 & 4.47 & 100.00 & 62.03 & 60.09 & 47.85 &  \\
PyramidKV & 26.09 & 45.10 & 51.55 & 58.95 & 42.82 & 36.25 & 29.90 & 22.98 & 20.39 & 70.50 & 88.21 & 41.14 & 4.51 & 100.00 & 58.75 & 59.28 & 47.28 &  \\
DynamicKV & 25.05 & 45.08 & 51.23 & 59.23 & 42.46 & 35.43 & 30.18 & 23.69 & 20.90 & 70.00 & 87.66 & 41.63 & 3.93 & 100.00 & 60.02 & 59.67 & 47.26 &  \\
KeyDiff & 21.55 & 25.35 & 34.09 & 48.31 & 32.03 & 28.97 & 25.85 & 21.89 & 17.25 & 67.00 & 72.76 & 22.78 & 4.07 & 100.00 & 27.38 & 32.44 & 36.36 &  \\
ATP & 26.25 & 45.44 & 52.55 & 58.95 & 42.50 & 37.66 & 28.38 & 24.04 & 19.83 & 71.00 & 88.79 & 40.45 & 4.39 & 100.00 & 60.99 & 60.44 & 47.60 & 19.7 \\
\midrule
\multicolumn{19}{l}{\textit{$\rho_{\max}=0.5$}}\\
Ada-SnapKV & 26.24 & 47.46 & 52.74 & 58.94 & 43.29 & 36.33 & 32.72 & 23.87 & 23.15 & 71.00 & 88.54 & 40.58 & 4.63 & 100.00 & 63.15 & 62.04 & 48.42 &  \\
Ada-PyramidKV & 26.52 & 47.23 & 53.61 & 58.73 & 42.45 & 36.31 & 31.38 & 24.15 & 21.54 & 71.00 & 88.54 & 40.73 & 4.34 & 100.00 & 60.84 & 60.71 & 48.00 &  \\
SnapKV & 26.14 & 47.54 & 52.84 & 58.74 & 43.50 & 35.96 & 32.68 & 24.15 & 23.15 & 71.00 & 88.79 & 40.58 & 4.93 & 100.00 & 63.77 & 61.76 & 48.47 &  \\
PyramidKV & 26.17 & 47.36 & 52.08 & 59.21 & 43.04 & 36.16 & 31.53 & 23.55 & 22.33 & 70.50 & 88.71 & 41.12 & 3.88 & 100.00 & 61.58 & 60.88 & 48.01 &  \\
DynamicKV & 25.96 & 47.33 & 52.63 & 59.25 & 43.37 & 36.47 & 32.64 & 23.90 & 22.82 & 70.50 & 88.71 & 41.82 & 4.01 & 100.00 & 62.88 & 61.57 & 48.37 &  \\
KeyDiff & 24.90 & 39.31 & 47.38 & 55.18 & 41.32 & 35.19 & 31.34 & 23.09 & 22.64 & 69.50 & 84.29 & 34.41 & 4.97 & 100.00 & 49.19 & 48.53 & 44.45 &  \\
ATP & 26.43 & 45.63 & 53.18 & 58.95 & 42.62 & 37.58 & 28.65 & 24.16 & 20.00 & 71.00 & 88.79 & 40.65 & 4.04 & 100.00 & 60.16 & 61.26 & 47.69 & 27.7 \\
\bottomrule
\end{tabular}
}
\end{table}